\documentclass[10pt]{article}
\usepackage{liveopd_style}
\usepackage{float}
\usepackage{array}
\usepackage{pgfplots}
\pgfplotsset{compat=1.18}
\definecolor{bpOurs}{RGB}{0,114,178}
\definecolor{bpPrior}{RGB}{213,94,0}
\definecolor{bpData}{RGB}{0,158,115}
\definecolor{bpAccent}{RGB}{230,159,0}
\definecolor{bpGray}{RGB}{110,110,110}
\definecolor{bpLight}{RGB}{238,238,238}
\colorlet{bpOursFill}{bpOurs!18}
\colorlet{bpPriorFill}{bpPrior!15}
\colorlet{bpDataFill}{bpData!15}

\title{LiveOPD: Advantage Freshness Governs Stability\\in Asynchronous On-Policy Distillation}
\shorttitle{LiveOPD: Asynchronous On-Policy Distillation}
\headerdate{2026-12-26}

\author{
  \textbf{Hejian Sang}$^{1,*}$\quad
  \textbf{Yuanda Xu}$^{2}$\quad
  \textbf{Zhengze Zhou}$^{3}$\quad
  \textbf{Zhichen Zeng}$^{1}$\\[3pt]
  {\small $^{1}$RadixArk\quad $^{2}$Princeton University\quad $^{3}$Cornell University}\\
  {\small $^{*}$Corresponding author:\ \href{mailto:hejian.sang@radixark.ai}{\texttt{hejian.sang@radixark.ai}}}
}
\date{}

\begin{document}
\maketitle

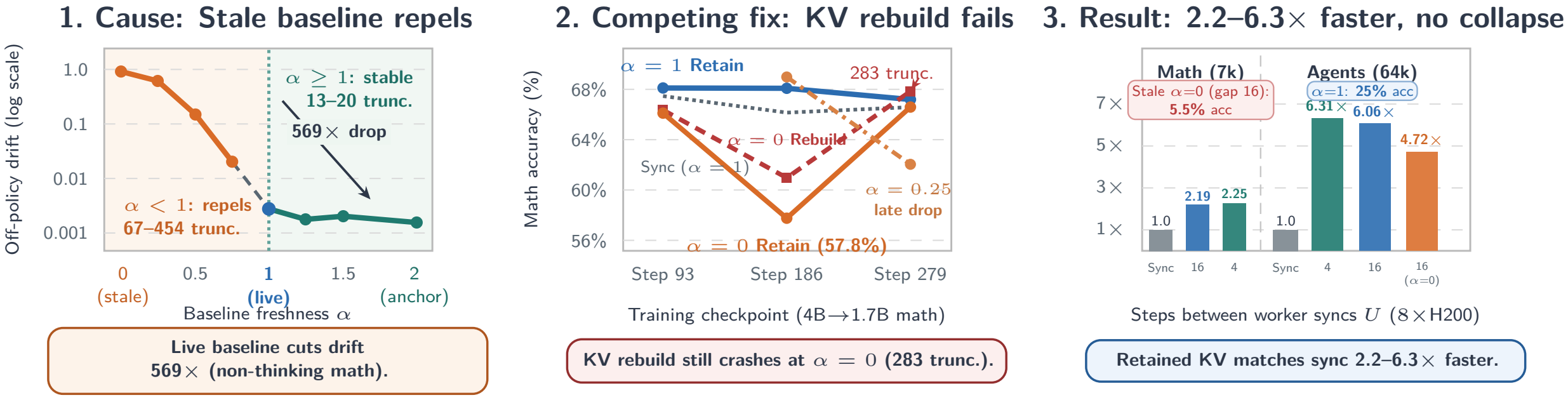
\begin{figure}[!htb]
\centering
\resizebox{\textwidth}{!}{%
\begin{tikzpicture}[font=\sffamily\scriptsize]

\begin{scope}[xshift=0cm]
  \node[font=\sffamily\bfseries\footnotesize, color=RuleGray] at (1.96, 2.75) {1.\ Cause: Stale baseline repels};
  \fill[AmberBg!85] (0.42,0.55) rectangle (1.99,2.48);
  \fill[SageBg!85]  (1.99,0.55) rectangle (3.55,2.48);
  \draw[gray!55, line width=0.5pt] (0.42,0.55) rectangle (3.55,2.48);
  \foreach \y/\lbl in {0.72/0.001, 1.24/0.01, 1.76/0.1, 2.28/1.0}{
    \draw[gray!28, dashed, line width=0.35pt] (0.42,\y) -- (3.55,\y);
    \node[anchor=east, font=\sffamily\tiny, color=MutedGray] at (0.39,\y) {\lbl};
  }
  \draw[AccentTeal!70, densely dotted, line width=0.85pt] (1.99,0.55) -- (1.99,2.48);
  \node[anchor=north, font=\sffamily\tiny, color=AccentOrange!90!black, align=center] at (0.60,0.52) {0\\(stale)};
  \node[anchor=north, font=\sffamily\tiny, color=MutedGray] at (1.29,0.52) {0.5};
  \node[anchor=north, font=\sffamily\tiny\bfseries, color=AccentBlue, align=center] at (1.99,0.52) {1\\(live)};
  \node[anchor=north, font=\sffamily\tiny, color=MutedGray] at (2.70,0.52) {1.5};
  \node[anchor=north, font=\sffamily\tiny, color=AccentTeal!90!black, align=center] at (3.38,0.52) {2\\(anchor)};
  \node[anchor=north, font=\sffamily\tiny, color=RuleGray] at (1.98, 0.14) {Baseline freshness $\alpha$};
  \node[rotate=90, anchor=south, font=\sffamily\tiny, text=RuleGray] at (-0.23, 1.52) {Off-policy drift (log scale)};
  \draw[AccentOrange, line width=1.45pt] plot coordinates {
    (0.58,2.26)(0.93,2.17)(1.29,1.85)(1.64,1.40)
  };
  \draw[MutedGray, line width=0.9pt, densely dashed] (1.64,1.40) -- (1.99,0.95);
  \draw[AccentTeal, line width=1.45pt] plot coordinates {
    (1.99,0.95)(2.34,0.85)(2.70,0.88)(3.40,0.82)
  };
  \foreach \x/\y in {0.58/2.26, 0.93/2.17, 1.29/1.85, 1.64/1.40}{
    \fill[AccentOrange] (\x,\y) circle (1.65pt);
  }
  \fill[AccentBlue] (1.99,0.95) circle (1.85pt);
  \foreach \x/\y in {2.34/0.85, 2.70/0.88, 3.40/0.82}{
    \fill[AccentTeal] (\x,\y) circle (1.65pt);
  }
  \node[font=\sffamily\tiny\bfseries, color=AccentOrange!90!black, align=left, anchor=north west] at (0.48, 1.18) {$\alpha<1$: repels\\67--454 trunc.};
  \node[font=\sffamily\tiny\bfseries, color=AccentTeal!90!black, align=right, anchor=north east] at (3.49, 2.40) {$\alpha\ge1$: stable\\13--20 trunc.};
  \draw[-{Stealth[length=3.5pt,width=3pt]}, color=RuleGray, line width=0.65pt] (2.12, 1.98) -- (2.96, 1.04);
  \node[font=\sffamily\tiny\bfseries, color=RuleGray, fill=SageBg, inner sep=1.2pt, anchor=west] at (2.16, 1.68) {569$\times$ drop};
  \node[draw=AccentOrange!80!black, fill=AmberBg, rounded corners=4pt, line width=0.6pt,
        text width=3.95cm, align=center, font=\sffamily\tiny\bfseries, inner sep=3.4pt, text=RuleGray]
        at (1.98, -0.50) {Live baseline cuts drift 569$\times$ (non-thinking math).};
\end{scope}

\begin{scope}[xshift=4.95cm]
  \node[font=\sffamily\bfseries\footnotesize, color=RuleGray] at (1.96, 2.75) {2.\ Competing fix: KV rebuild fails};
  \draw[gray!55, line width=0.5pt] (0.42,0.55) rectangle (3.55,2.48);
  \foreach \y/\lbl in {0.65/56, 1.13/60, 1.61/64, 2.09/68}{
    \draw[gray!28, dashed, line width=0.35pt] (0.42,\y) -- (3.55,\y);
    \node[anchor=east, font=\sffamily\tiny, color=MutedGray] at (0.39,\y) {\lbl\%};
  }
  \node[anchor=north, font=\sffamily\tiny, color=MutedGray] at (0.80,0.52) {Step 93};
  \node[anchor=north, font=\sffamily\tiny, color=MutedGray] at (1.98,0.52) {Step 186};
  \node[anchor=north, font=\sffamily\tiny, color=MutedGray] at (3.16,0.52) {Step 279};
  \node[anchor=north, font=\sffamily\tiny, color=RuleGray] at (1.98, 0.14) {Training checkpoint (4B$\to$1.7B math)};
  \node[rotate=90, anchor=south, font=\sffamily\tiny, text=RuleGray] at (-0.23, 1.52) {Math accuracy (\%)};
  \draw[MutedGray, densely dotted, line width=1.0pt] (0.80,2.026) -- (1.98,1.868) -- (3.16,1.920);
  \draw[AccentBlue, line width=1.45pt] (0.80,2.103) -- (1.98,2.100) -- (3.16,1.993);
  \draw[AccentRed, densely dashed, line width=1.25pt] (0.80,1.893) -- (1.98,1.246) -- (3.16,2.071);
  \draw[AccentOrange, line width=1.35pt] (0.80,1.863) -- (1.98,0.861) -- (3.16,1.921);
  \draw[AmberBorder, dash pattern=on 3pt off 1.5pt on 1pt off 1.5pt, line width=1.15pt] (1.98,2.208) -- (3.16,1.375);
  \foreach \x/\y in {0.80/2.103, 1.98/2.100, 3.16/1.993}{\fill[AccentBlue] (\x,\y) circle (1.55pt);}
  \foreach \x/\y in {0.80/1.893, 1.98/1.246, 3.16/2.071}{\fill[AccentRed] (\x,\y) ++(-1.3pt,-1.3pt) rectangle ++(2.6pt,2.6pt);}
  \foreach \x/\y in {0.80/1.863, 1.98/0.861, 3.16/1.921}{\fill[AccentOrange] (\x,\y) circle (1.55pt);}
  \foreach \x/\y in {1.98/2.208, 3.16/1.375}{\fill[AmberBorder] (\x,\y) circle (1.5pt);}
  \node[font=\sffamily\tiny\bfseries, color=AccentBlue, anchor=south] at (0.98, 2.14) {$\alpha=1$ Retain};
  \node[font=\sffamily\tiny, color=MutedGray, anchor=west, scale=0.88] at (0.48, 1.34) {Sync ($\alpha=1$)};
  \node[font=\sffamily\tiny\bfseries, color=AccentRed, anchor=south, scale=0.90] at (1.98, 1.45) {$\alpha=0$ Rebuild};
  \node[font=\sffamily\tiny\bfseries, color=AccentOrange!95!black, anchor=north] at (1.98, 0.80) {$\alpha=0$ Retain (57.8\%)};
  \node[font=\sffamily\tiny\bfseries, color=AmberBorder!90!black, align=center, anchor=north, scale=0.90] at (3.14, 1.30) {$\alpha=0.25$\\late drop};
  \node[font=\sffamily\tiny, color=AccentRed, anchor=east] at (3.51, 2.25) {283 trunc.};
  \draw[-{Stealth[length=2.8pt,width=2.5pt]}, color=AccentRed, line width=0.5pt] (3.24, 2.20) -- (3.17, 2.09);
  \node[draw=AccentRed!80!black, fill=RoseBg, rounded corners=4pt, line width=0.6pt,
        text width=3.95cm, align=center, font=\sffamily\tiny\bfseries, inner sep=3.4pt, text=RuleGray]
        at (1.98, -0.50) {KV rebuild still crashes at $\alpha=0$ (283 trunc.).};
\end{scope}

\begin{scope}[xshift=9.90cm]
  \node[font=\sffamily\bfseries\footnotesize, color=RuleGray] at (1.96, 2.75) {3.\ Result: 2.2--6.3$\times$ faster, no collapse};
  \draw[gray!55, line width=0.5pt] (0.42,0.55) rectangle (3.55,2.48);
  \foreach \y/\lbl in {0.75/1, 1.15/3, 1.55/5, 1.95/7}{
    \draw[gray!28, dashed, line width=0.35pt] (0.42,\y) -- (3.55,\y);
    \node[anchor=east, font=\sffamily\tiny, color=MutedGray] at (0.39,\y) {\lbl$\times$};
  }
  \fill[MutedGray!72]   (0.49,0.55) rectangle (0.71,0.75);
  \fill[AccentBlue!90]  (0.84,0.55) rectangle (1.06,0.988);
  \fill[AccentTeal!90]  (1.19,0.55) rectangle (1.41,1.000);
  \draw[gray!45, densely dashed] (1.55,0.55) -- (1.55,2.48);
  \fill[MutedGray!72]   (1.67,0.55) rectangle (1.91,0.75);
  \fill[AccentTeal!90]  (2.04,0.55) rectangle (2.34,1.812);
  \fill[AccentBlue!90]  (2.49,0.55) rectangle (2.79,1.762);
  \fill[AccentOrange!88](2.94,0.55) rectangle (3.24,1.494);
  \node[font=\sffamily\tiny, color=RuleGray, anchor=south, scale=0.78, inner sep=1pt] at (0.60,0.76) {1.0};
  \node[font=\sffamily\tiny\bfseries, color=AccentBlue, anchor=south, scale=0.72, inner sep=1pt] at (0.95,1.00) {2.19};
  \node[font=\sffamily\tiny\bfseries, color=AccentTeal, anchor=south, scale=0.72, inner sep=1pt] at (1.30,1.02) {2.25};
  \node[font=\sffamily\tiny, color=RuleGray, anchor=south, scale=0.78, inner sep=1pt] at (1.79,0.76) {1.0};
  \node[font=\sffamily\tiny\bfseries, color=AccentTeal, anchor=south, scale=0.78, inner sep=1pt] at (2.19,1.83) {6.31$\times$};
  \node[font=\sffamily\tiny\bfseries, color=AccentBlue, anchor=south, scale=0.78, inner sep=1pt] at (2.64,1.78) {6.06$\times$};
  \node[font=\sffamily\tiny\bfseries, color=AccentOrange!95!black, anchor=south, scale=0.78, inner sep=1pt] at (3.09,1.51) {4.72$\times$};
  \node[font=\sffamily\tiny, anchor=north, color=MutedGray, scale=0.68] at (0.60,0.52) {Sync};
  \node[font=\sffamily\tiny, anchor=north, color=MutedGray, scale=0.68] at (0.95,0.52) {16};
  \node[font=\sffamily\tiny, anchor=north, color=MutedGray, scale=0.68] at (1.30,0.52) {4};
  \node[font=\sffamily\tiny, anchor=north, color=MutedGray, scale=0.68] at (1.79,0.52) {Sync};
  \node[font=\sffamily\tiny, anchor=north, color=MutedGray, scale=0.68] at (2.19,0.52) {4};
  \node[font=\sffamily\tiny, anchor=north, color=MutedGray, scale=0.68] at (2.64,0.52) {16};
  \node[font=\sffamily\tiny, anchor=north, color=MutedGray, scale=0.62, align=center] at (3.09,0.52) {16\\($\alpha$=0)};
  \node[font=\sffamily\tiny\bfseries, color=RuleGray, anchor=north] at (0.98, 2.45) {Math (7k)};
  \node[font=\sffamily\tiny\bfseries, color=RuleGray, anchor=north] at (2.52, 2.45) {Agents (64k)};
  \node[font=\sffamily\tiny, color=AccentRed, fill=RoseBg, draw=AccentRed!55, rounded corners=2pt, inner sep=1.4pt, scale=0.80, align=center, anchor=north] at (0.98, 2.18) {Stale $\alpha$=0 (gap 16):\\\textbf{5.5\%} acc};
  \node[font=\sffamily\tiny, color=AccentBlue, fill=BlueBg, draw=AccentBlue!55, rounded corners=2pt, inner sep=1.2pt, scale=0.80, anchor=south] at (2.52, 1.98) {$\alpha$=1: \textbf{25\%} acc};
  \node[anchor=north, font=\sffamily\tiny, color=RuleGray] at (1.98, 0.14) {Steps between worker syncs $U$ ($8\times$H200)};
  \node[draw=AccentBlue!85!black, fill=BlueBg, rounded corners=4pt, line width=0.6pt,
        text width=3.95cm, align=center, font=\sffamily\tiny\bfseries, inner sep=3.4pt, text=RuleGray]
        at (1.98, -0.50) {Retained KV matches sync 2.2--6.3$\times$ faster.};
\end{scope}
\end{tikzpicture}}
\caption{\textbf{Keep the advantage live, not the KV cache.} Here $\alpha$ blends between the old rollout student probability ($\alpha=0$) and the live trainer probability ($\alpha=1$) inside the advantage, and $U$ is the number of optimizer steps between worker weight syncs. \textbf{(1)} Moving from stale ($\alpha=0$) to live ($\alpha=1$) cuts off-policy drift $569\times$ and eliminates heavy evaluation truncation (``trunc.'', 32k limit) on non-thinking math ($4\text{B}\!\to\!1.7\text{B}$). \textbf{(2)} Rebuilding rollout KV caches after weight syncs still allows mid-training collapse and 283 truncations at $\alpha=0$, while $\alpha=0.25$ hides a late drop; live $\alpha=1$ stays flat near synchronous training. \textbf{(3)} Retaining KV caches on $8\times$H200 GPUs runs $2.19\times$--$2.25\times$ faster on 7k math and $6.06\times$--$6.31\times$ faster on 64k multi-turn agents, avoiding the uncentered $\alpha=0$ collapse (5.5\% accuracy; orange bar shows centered $\alpha=0$) at sync gap $U=16$.}
\label{fig:hero}
\end{figure}

\begin{abstract}
Asynchronous on-policy distillation removes the straggler waits of training a student model on its own rollouts with teacher feedback, but stale rollouts destabilize reverse-KL learning. Across 60 math runs and 64k-context multi-turn agents using one teacher score per token, we compare keeping the student probability live inside the advantage against rebuilding rollout KV caches after weight updates. We show that \textbf{the advantage baseline, not the KV cache, governs stability}. Blending the stale rollout baseline ($\alpha=0$) with the live trainer baseline ($\alpha=1$) yields an exact gradient decomposition: any $\alpha<1$ \textbf{repels the student from the sampling policy}, while $\alpha>1$ adds a stabilizing anchor toward it. Off-policy drift drops \textbf{569$\boldsymbol{\times}$} across $\alpha=1$ on non-thinking math (stabilizing by $\alpha=0.5$ on thinking math), whereas stale baselines cause delayed oscillation and heavy length truncation. Rebuilding KV caches gives no reliable gain at $\alpha=1$ and fails to prevent instability or truncation bloat at $\alpha=0$. Retaining KV caches with live baselines ($\alpha=1.0$ on agents; $\alpha=1.25$ on math at $\mathrm{LR}=10^{-6}$, shifting toward $\alpha=2.0$ at $10^{-5}$) matches synchronous distillation while running \textbf{2.19$\boldsymbol{\times}$--2.25$\boldsymbol{\times}$ faster on math and 6.06$\boldsymbol{\times}$--6.31$\boldsymbol{\times}$ faster on 64k agents}.
\end{abstract}

\section{Introduction}

On-policy distillation (OPD) trains a student language model on its own rollouts using per-token teacher log-probabilities~\citep{agarwal2024gkd,gu2024minillm,li2026rethinking}. In long-horizon reasoning and multi-turn agents, slow trajectories stall synchronous batches~\citep{kang2026asyncopd}. Asynchronous pipelines remove that barrier by updating the student while workers keep decoding~\citep{fu2025areal,piche2025pipelinerl,kang2026asyncopd}.

Closest to our work, AsyncOPD~\citep{kang2026asyncopd} shows that forward KL resists staleness better than reverse KL, using multi-sample teacher caches and KV-state reconstruction (\S\ref{sec:related}, Table~\ref{tab:vs_asyncopd}). Here we ask a leaner question: \emph{when storing only one teacher scalar per sampled token, which state actually needs to stay current?}

The answer sits inside the advantage baseline (Figure~\ref{fig:hero}). Letting $t$, $p$, and $q$ denote teacher, live trainer, and stale sampler probabilities, the family $A_\alpha$ blends stale ($\alpha=0$) and live ($\alpha=1$) baselines (\S\ref{sec:prelim}). Under exact importance weighting, its expected gradient splits into reverse-KL descent toward the teacher plus $(1-\alpha)\nabla_\theta\KL(p\parallel q)$: any $\alpha<1$ actively repels the student from the sampler, while $\alpha>1$ anchors it toward the sampler.

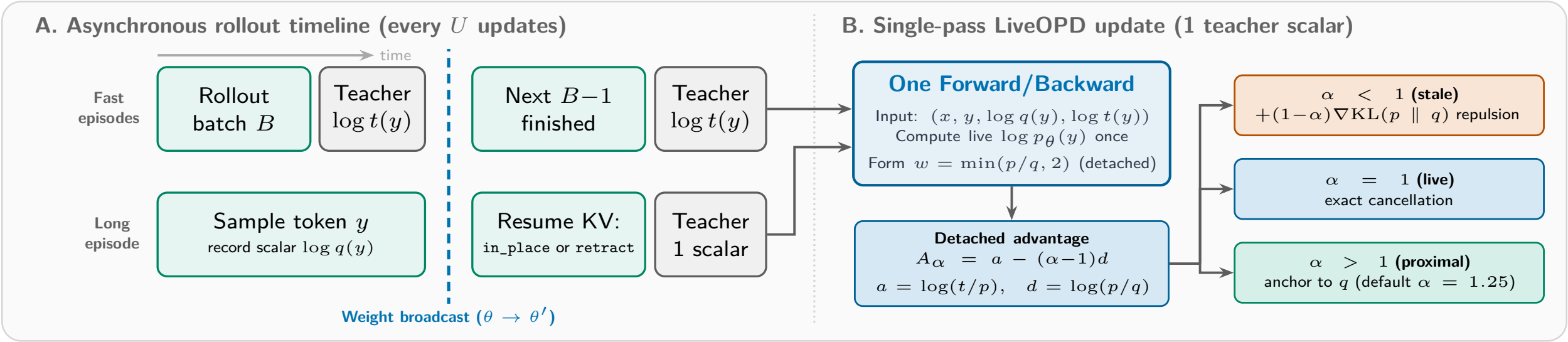
\begin{figure}[t]
\centering
\resizebox{\textwidth}{!}{%
\begin{tikzpicture}[
  x=1cm, y=1cm, font=\sffamily\scriptsize,
  every node/.style={align=center, inner sep=1.5pt},
  box/.style={draw=#1!85!black, fill=#1!10, line width=0.65pt, rounded corners=3pt},
  pill/.style={draw=#1!85!black, fill=#1!16, line width=0.55pt, rounded corners=2.5pt},
  flow/.style={-{Stealth[length=4.5pt]}, line width=0.75pt, draw=bpGray!85!black}
]
  \draw[bpGray!28, fill=bpLight!28, rounded corners=6pt, line width=0.5pt] (-0.15,-0.15) rectangle (17.05,3.58);

  \node[font=\sffamily\bfseries\scriptsize, color=bpGray!90!black, anchor=west] at (0.15,3.30) {A.\ Asynchronous rollout timeline (every $U$ updates)};
  \node[font=\sffamily\bfseries\scriptsize, color=bpGray!90!black, anchor=west] at (9.02,3.30) {B.\ Single-pass LiveOPD update (1 teacher scalar)};
  \draw[bpGray!30, densely dotted, line width=0.6pt] (8.78,0.05) -- (8.78,3.44);

  \node[anchor=east, font=\sffamily\bfseries\tiny, color=bpGray!90!black] at (1.42,2.40) {Fast\\episodes};
  \node[anchor=east, font=\sffamily\bfseries\tiny, color=bpGray!90!black] at (1.42,1.02) {Long\\episode};

  \draw[box=bpData] (1.56,1.94) rectangle (3.24,2.86) node[midway] {Rollout\\batch $B$};
  \draw[box=bpGray] (3.34,1.94) rectangle (4.50,2.86) node[midway] {Teacher\\$\log t(y)$};
  \draw[box=bpData] (1.56,0.56) rectangle (4.50,1.48) node[midway] {Sample token $y$\\[-1pt]{\tiny record scalar $\log q(y)$}};

  \draw[bpOurs, densely dashed, line width=1.0pt] (4.76,0.22) -- (4.76,3.06);
  \node[font=\sffamily\bfseries\tiny, text=bpOurs, fill=bpLight!28, inner sep=1pt] at (4.76,0.12) {Weight broadcast ($\theta\to\theta'$)};

  \draw[box=bpData] (5.02,1.94) rectangle (6.92,2.86) node[midway] {Next $B{-}1$\\finished};
  \draw[box=bpData] (5.02,0.56) rectangle (6.92,1.48) node[midway] {Resume KV:\\[-1pt]{\tiny \texttt{in\_place} or \texttt{retract}}};
  \node[box=bpGray, minimum width=1.22cm, minimum height=0.92cm] (ttop) at (7.64,2.40) {Teacher\\$\log t(y)$};
  \node[box=bpGray, minimum width=1.22cm, minimum height=0.92cm] (tbot) at (7.64,1.02) {Teacher\\1 scalar};

  \draw[flow, bpGray!60] (1.56,2.99) -- (3.94,2.99) node[right, font=\sffamily\tiny] {time};

  \node[box=bpOurs, line width=0.8pt, minimum width=3.45cm, minimum height=1.32cm,
        text width=3.20cm, inner sep=4pt] (pass) at (10.95,2.24)
    {{\bfseries\scriptsize\color{bpOurs}One Forward/Backward}\\[3pt]
     {\tiny\color{RuleGray}Input: $(x, y, \log q(y), \log t(y))$\\
      Compute live $\log p_\theta(y)$ once\\
      Form $w=\min(p/q,2)$ (detached)}};

  \node[pill=bpOurs, minimum width=3.45cm, minimum height=0.84cm,
        text width=3.20cm, inner sep=3.5pt] (adv) at (10.95,0.70)
    {{\tiny\textbf{Detached advantage}\\
      $A_\alpha = a - (\alpha{-}1)d$\\
      $a=\log(t/p),\;\; d=\log(p/q)$}};

  \draw[flow] (ttop.east) -- (pass.west |- ttop.east);
  \draw[flow] (tbot.east) -- ++(0.30,0) |- ([yshift=-0.26cm]pass.west);

  \draw[flow] (pass.south) -- (adv.north);

  \node[pill=bpPrior, minimum width=3.40cm, minimum height=0.66cm,
        text width=3.15cm, inner sep=3pt, font=\sffamily\tiny] (r1) at (15.10,2.44)
    {\textbf{$\alpha < 1$ (stale)}\\$+(1{-}\alpha)\nabla\KL(p\parallel q)$ repulsion};
  \node[pill=bpOurs, minimum width=3.40cm, minimum height=0.66cm,
        text width=3.15cm, inner sep=3pt, font=\sffamily\tiny] (r2) at (15.10,1.52)
    {\textbf{$\alpha = 1$ (live)}\\exact cancellation};
  \node[pill=bpData, minimum width=3.40cm, minimum height=0.66cm,
        text width=3.15cm, inner sep=3pt, font=\sffamily\tiny] (r3) at (15.10,0.60)
    {\textbf{$\alpha > 1$ (proximal)}\\anchor to $q$ (default $\alpha=1.25$)};

  \coordinate (rail) at (13.02,0.70);
  \draw[line width=0.75pt, draw=bpGray!85!black] (adv.east) -- (rail);
  \draw[flow] (rail) |- (r1.west);
  \draw[flow] (rail) |- (r2.west);
  \draw[flow] (rail) |- (r3.west);
\end{tikzpicture}}
\caption{\textbf{LiveOPD single-pass asynchronous pipeline.} \textbf{(A)} Long rollouts retain their recorded draw-time scalar $\log q(y)$ across weight broadcasts under either \texttt{in\_place} or \texttt{retract} KV policy. \textbf{(B)} Given strictly one frozen teacher scalar $\log t(y)$ per sampled token, one training pass computes live $\log p_\theta(y)$ and detached $w\,A_\alpha$, exposing the sign flip at $\alpha=1$ (Eq.~\ref{eq:kl-decomp}).}
\label{fig:overview}
\end{figure}

We test this prediction with \textbf{LiveOPD} across non-thinking math, thinking math, and 64k-context multi-turn Terminal-Bench~2.1 agents~\citep{ivison2026tmax,merrill2026terminalbench,terminalbench2026release} (Figure~\ref{fig:overview}). To keep the narrative concise and readable, the main text presents summary tables and decisive comparisons; complete per-run logs, confidence intervals, and legacy archives appear in Appendices~\ref{app:roadmap}--\ref{app:centering} (indexed in Table~\ref{tab:app_roadmap}). Our contributions are:
\begin{enumerate}
  \item \textbf{KL-repulsion mechanism (\S\ref{sec:kl-mech}).} Exact decomposition explains the $569\times$ drift drop at $\alpha=1$ on non-thinking math and why higher learning rates shift stability toward $\alpha=2.0$.
  \item \textbf{Single-pass, 1-token recipe (\S\ref{sec:recipe}).} One scalar $\log t(y)$ per sampled token recovers $67\%$--$89\%$ of RL-teacher math gaps (and $20\%$--$24\%$ on 64k agents).
  \item \textbf{KV decoupling (\S\ref{sec:cache-policy}).} Rebuilding rollout KV caches neither improves $\alpha=1$ accuracy nor fixes $\alpha=0$ crashes, truncations, or length bloat.
  \item \textbf{Delayed failure phenomenology (\S\ref{sec:phenomenology}).} At $\mathrm{LR}=10^{-6}$, stale baselines hide behind mid-epoch peaks and late truncation spikes, missed by single-checkpoint evaluation.
  \item \textbf{64k agent scaling (\S\ref{sec:tmax4k}, \S\ref{sec:recipe}).} Retained-KV async runs $2.2\times$ faster on math and $6.1\times$--$6.3\times$ faster on 64k agents, where larger update intervals expose uncentered $\alpha=0$ collapse.
\end{enumerate}

\section{Method and Experimental Setup}
\label{sec:prelim}

\subsection{Continuous Advantage Family and Gradient Decomposition}
For prompt prefix $x$ and sampled token $y$, let $t(y)$ be the frozen teacher probability, $p(y)=p_\theta(y\mid x)$ the current trainer probability, and $q(y)$ the probability recorded when $y$ was drawn (possibly under older weights; cf.~\citealp{li2026rethinking}). Every $U$ updates, SGLang~\citep{zheng2024sglang} rollout workers load updated weights while either retaining KV caches (\emph{Retain}) or reconstructing them (\emph{Rebuild}).

We define the detached advantage family ($\alpha\ge 0$):
\begin{equation}
  A_\alpha(y) = \log t(y) - \alpha\log p(y) - (1-\alpha)\log q(y),
  \label{eq:advantage}
\end{equation}
where $\alpha=0$ is the stale sampler baseline, $\alpha=1$ is the live trainer baseline, and $\alpha>1$ adds a proximal anchor. With detached importance weight $w_i \in \{1,\, p/q,\, \min(p/q, 2)\}$ (our default is \emph{truncated importance sampling}, TIS, with cap $2$, i.e.\ $w_i = \min(p_i/q_i, 2)$, rather than PPO clipping), LiveOPD computes $p$ once inside the backward pass and minimizes
\begin{equation}
  \mathcal{L}(\theta) = -\frac{1}{|I(\mathcal{B})|}\sum_{i\in I(\mathcal{B})}\sg\bigl[w_i(y_i)\,A_{\alpha,i}(y_i)\bigr]\log p_\theta(y_i\mid x_i).
  \label{eq:batch_loss}
\end{equation}
At a fixed prefix with exact importance ratio $r(y)=p(y)/q(y)$ and score $g(y)=\nabla_\theta\log p(y)$, the expected negative gradient decomposes exactly (proof in Appendix~\ref{app:derivation}):
\begin{equation}
  \E_{y\sim q}\bigl[r(y)A_\alpha(y)g(y)\bigr] = -\nabla_\theta\KL(p\parallel t) + (1-\alpha)\nabla_\theta\KL(p\parallel q).
  \label{eq:kl-decomp}
\end{equation}
Any $\alpha<1$ injects gradient ascent on $\KL(p\parallel q)$, actively pushing the student away from the sampling policy. That repulsion vanishes only at $\alpha=1$, and for $\alpha>1$ turns into a proximal anchor corresponding to distilling toward $u_\alpha(v)\propto t(v)^{1/\alpha}q(v)^{1-1/\alpha}$.

This requirement is not an artifact of exact importance weighting. Write $\Delta_\alpha^z=\E_{y\sim q}[w(y)A_\alpha(y)(e_y-p)]$ for the expected negative logit direction at a fixed prefix (with unit vector $e_y$).

\begin{proposition}[Agreement at a fixed prefix]
\label{prop:sc_opd}
Let $p,q,t$ have full support on a common finite vocabulary, and use Eq.~\eqref{eq:advantage} for any $\alpha\ge 0$ with the same finite, strictly positive detached weights $w$ across $\alpha$ (including TIS). For the live baseline ($\alpha=1$), $p=t$ is the unique interior zero of $\Delta_1^z$, and the update vanishes on every draw there. For $q\ne t$, at $p=t$ the same weights give
\begin{equation}
\label{eq:agreement}
  \Delta_\alpha^z=(1-\alpha)\Delta_0^z,\qquad \Delta_0^z\ne 0.
\end{equation}
\end{proposition}
\noindent The proof appears in Appendix~\ref{app:proof_prop1} (together with a per-draw Lyapunov test in Proposition~\ref{prop:draw}). On a two-token example with $q=(0.1,0.9)$, $p=t=(0.4,0.6)$, and cap $2$, the stale baseline ($\alpha=0$) still pushes the first logit upward by $+0.264$; $\alpha=0.5$ halves that push, $\alpha=2$ reverses it, and only $\alpha=1$ leaves agreement untouched.

\subsection{Three Pillars and Shared Protocol}
\label{sec:protocol}
\label{sec:generalization}
Following \citet{li2026rethinking}, both math suites train for one full epoch ($279$ updates, batch $64\times 4=256$, max response $7{,}168$, constant Adam $\mathrm{LR}=10^{-6}$, sampled-token loss, \texttt{\textbackslash boxed\{\}} prompting and grading) on \texttt{dapo-math-17k}~\citep{yu2025dapo}. We evaluate with AIME~2024/2025, AMC~2023, and (for Pair~1) MATH500~\citep{hendrycks2021math,lightman2023verify}, reporting macro accuracy, 32k-token truncation counts (\emph{trunc.}), gap recovery, and off-policy drift (\texttt{sc\_drift\_share}; exact formulas, hyperparameters, and node specs in Appendix~\ref{app:v2-protocol}). All timing and speedup measurements are reported on $8\times$H200 GPUs; full cluster specs and per-run assignments appear in Appendix~\ref{app:v2-nodes}.
\begin{itemize}
  \item \textbf{Pair~1 (non-thinking math):} \texttt{Qwen3-4B-RL-Math}$\to$\texttt{Qwen3-1.7B}~\citep{yang2025qwen3} (init $34.95\%$, teacher $80.57\%$).
  \item \textbf{Pair~2 (thinking math):} \texttt{JustRL-1.5B}~\citep{he2025justrl}$\to$\texttt{R1-Distill-Qwen-1.5B}~\citep{deepseek2025r1} (init $42.38\%$, teacher $60.69\%$).
  \item \textbf{Pillar~3 (64k multi-turn agents):} \texttt{Qwen3.6-27B}$\to$\texttt{Qwen3.5-9B} on \texttt{tmax-4k}~\citep{ivison2026tmax}, evaluated on Terminal-Bench~2.1 (89 tasks $\times 8$; valid-only teacher $44.22\%$, prior base $20.14\%$).
\end{itemize}
Our PPO baseline~\citep{schulman2017ppo} clips ratios to $[0.8, 1.28]$ on $A_0$. Earlier \texttt{Qwen3-8B/14B}$\to$\texttt{1.7B} sweeps are summarized in Appendix~\ref{app:roadmap} (Tables~\ref{tab:reconciliation}, \ref{tab:alpha_sweep}, and~\ref{tab:unit125}).

\section{Main Results}
\label{sec:phenomenology}

\begin{takeaways}
\begin{itemize}
  \item \textbf{RL teachers lift math recovery to 67\%--89\%} (64k agents reach $20\%$--$24\%$).
  \item \textbf{Stale baselines fail through delayed drops and truncation,} which live ($\alpha\ge1$) baselines prevent on math and at $U=16$ on 64k agents.
\end{itemize}
\end{takeaways}

\subsection{Pair 1: Non-Thinking Math}
\label{sec:p1}
Table~\ref{tab:p1_summary} condenses all 32 full-epoch $\mathrm{LR}=10^{-6}$ Pair~1 runs (full per-run table in Appendix~\ref{app:v2-tables}, Table~\ref{tab:p1_main}). Three patterns stand out: (1) at $U=16$, every $\alpha<1$ run degrades or inflates truncations, with $\alpha=0.25$ illustrating a sharp \emph{mid-checkpoint trap} (highest at step 186, then falling $-6.94$ pp by step 279), while shrinking $U$ from $16$ to $4$ at $\alpha=0$ rescues the mid-epoch crash ($+7.50$ pp at step 186; $68.8\%$ final, matching the 64k-agent $U$-threshold) yet still leaves $82$ truncations ($5.1\times$ $\alpha=1$); (2) at $\alpha\ge1$, retained-KV async matches synchronous training at both $U=16$ and $U=4$ while keeping truncations low ($14$--$29$ vs.\ $67$--$283$ below $\alpha=1$); and (3) $\alpha=1.25$ trims drift and truncations over $\alpha=1$, posting a small gain ($+0.37$ pp across three seeds, within seed variance; Table~\ref{tab:v2_seed_stats}). Stripping the outer importance weight ($w=1$) drops accuracy by $1.86$ pp against its matched TIS control.

\begin{table}[!htbp]
\centering
\footnotesize
\setlength{\tabcolsep}{4.5pt}
\caption{\textbf{Pair~1 summary (32 runs, $\mathrm{LR}=10^{-6}$): $\alpha<1$ collapses or truncates; $\alpha\ge1$ matches sync.} Full per-run and benchmark splits appear in Table~\ref{tab:p1_main} (Appendix~\ref{app:v2-tables}). Parentheses give mean 32k eval truncations out of $3{,}600$ trials.}
\label{tab:p1_summary}
\begin{tabular}{@{}lcclcl@{}}
\toprule
Method / Baseline & Seeds & @186 (trunc.) & @279 (trunc.) & Rec.\ (\%) & Key takeaway \\
\midrule
Sync, $\alpha=1.0$ ($U=1$) & 1 & 66.2\% (18) & 66.6\% (14) & 69.3 & Synchronous anchor \\
Sync, $\alpha=1.25$ ($U=1$) & 1 & 66.7\% (16) & 66.4\% (14) & 68.9 & $-0.20$ pp vs.\ sync $\alpha=1$ \\
\midrule
Async $\alpha=0$, Retain & 3 & \textbf{60.0\%} (26) & \textbf{63.3\%} (\textbf{141}) & 62.1 & Oscillates; severe trunc. \\
Async $\alpha=0$, $U=4$ & 1 & 65.3\% (13) & \textbf{68.8\%} (\textbf{82}) & 74.1 & Small $U$ averts crash; $5\times$ trunc. \\
Async $\alpha=0$, Rebuild KV & 1 & \textbf{61.0\%} (55) & 67.8\% (\textbf{283}) & 72.1 & Still crashes; $20\times$ trunc. \\
Async $\alpha=0$, Centered & 1 & 65.4\% (\textbf{120}) & \textbf{60.8\%} (8) & 56.6 & Worst final accuracy \\
Async $\alpha=0.25$ & 1 & \textbf{69.0\%} (\textbf{118}) & \textbf{62.0\%} (9) & 59.4 & Mid-checkpoint trap \\
Async $\alpha=0.50 / 0.75$ & 1 ea. & 66.1 / 67.5\% & 67.5 / 68.1\% (\textbf{67/75}) & 71--73 & Hidden truncation bloat \\
\midrule
Async $\alpha=1.0$ ($U=16$) & 3 & 67.4\% (29) & 66.7\% (29) & 69.5 & Matches sync ($2.19\times$) \\
Async $\alpha=1.0$ ($U=4$) & 1 & 67.1\% (20) & 66.8\% (16) & 69.8 & Matches sync ($2.25\times$) \\
Async $\alpha=1.25$ ($U=16$) & 3 & 66.6\% (26) & \textbf{67.0\%} (18) & 70.3 & Lowest caps ($+0.37$ pp) \\
Async $\alpha=1.50$ ($U=16$) & 2 & 66.4\% (20) & 66.6\% (18) & 69.4 & Smooth tail above $1.25$ \\
Async $\alpha=1.0$, Rebuild / Cen. & 3 ea. & 66.8 / 66.2\% & 66.8 / 66.8\% (16/18) & 69.9 & Parity with $\alpha=1.0$ \\
Async PPO clip & 3 & 66.9\% (19) & 66.6\% (14) & 69.3 & Competitive on Pair~1 \\
Async $\alpha=1.25$, $w=1$ (no TIS) & 1 & 66.8\% (41) & 66.2\% (15) & 68.4 & $-1.86$ pp vs.\ TIS control \\
\bottomrule
\end{tabular}
\end{table}

\subsection{Pair 2: Thinking Math}
\label{sec:p2}
Table~\ref{tab:p2_summary} condenses all 23 full-epoch $\mathrm{LR}=10^{-6}$ Pair~2 runs (full table in Table~\ref{tab:p2_main}, Appendix~\ref{app:v2-tables}). Pair~2 confirms two core findings and adds one important nuance:
\begin{itemize}
  \item \textbf{Same failure at $\alpha=0$, earlier plateau at $\alpha\ge0.5$.} Stale $\alpha=0$ again drops accuracy and quadruples truncations, even with KV rebuild or centering (centering produces the worst run overall, $53.7\%$). Unlike Pair~1's sharp boundary at $\alpha=1$, thinking models stabilize by $\alpha=0.50$, and $\alpha=2.00$ achieves the highest score on that sweep ($58.5\%$).
  \item \textbf{Modest $\alpha=1.25$ gain over $\alpha=1$, parity with sync, and PPO shortening.} Across three seeds, $\alpha=1.25$ beats $\alpha=1.0$ consistently ($+1.22$ pp; pooled with Pair~1: $+0.80$ pp, $p=0.056$, Table~\ref{tab:v2_seed_stats}), though 2-seed synchronous $\alpha=1$ ($58.3\%$) still matches it. Matched $2\times2$ tests show $\alpha=1.25$ slightly hurts sync ($-0.20$/$-1.11$ pp) while helping async over sync $\alpha=1.25$ ($+0.66$/$+1.34$ pp; pooled DiD $+1.53$ pp, $n=1$/pair, driven by Pair~2). Meanwhile, PPO clipping shortens \texttt{<think>} outputs by $12\%$--$22\%$ and trails $\alpha=1.25$ by $-1.66$ pp.
\end{itemize}

\begin{table}[!htbp]
\centering
\footnotesize
\setlength{\tabcolsep}{4.5pt}
\caption{\textbf{Pair~2 summary (23 runs, $\mathrm{LR}=10^{-6}$): $\alpha=0$ bloats; $\alpha\ge0.5$ stabilizes; PPO shortens \texttt{<think>}.} Full per-run splits appear in Table~\ref{tab:p2_main} (Appendix~\ref{app:v2-tables}). Parentheses give mean 32k eval truncations out of $1{,}600$ trials.}
\label{tab:p2_summary}
\begin{tabular}{@{}lccll@{}}
\toprule
Method / Baseline & Seeds & @279 (trunc.) & Rec.\ (\%) & Key takeaway \\
\midrule
Sync, $\alpha=1.0$ ($U=1$) & 2 & \textbf{58.3\%} (10) & 86.8 & Highest mean; sync anchor \\
Sync, $\alpha=1.25$ ($U=1$) & 1 & 57.3\% (10) & 81.7 & $-1.11$ pp vs.\ sync $\alpha=1$ \\
\midrule
Async $\alpha=0$, Retain & 2 & \textbf{55.5\%} (\textbf{60}) & 71.7 & $-1.7$ pp vs.\ $\alpha=1$; $4\times$ trunc. \\
Async $\alpha=0$, Rebuild / Cen. & 1 ea. & 56.6 / \textbf{53.7\%} (\textbf{49/78}) & 77.6 / 61.7 & Neither fixes bloat; cen.\ worst \\
Async $\alpha=0.50 / 1.50 / 2.00$ & 1 ea. & 57.8 / 57.4 / \textbf{58.5\%} (9--18) & 82--88 & Plateau already by $\alpha=0.50$ \\
\midrule
Async $\alpha=1.0$ ($U=16$) & 3 & 56.9\% (14) & 79.0 & Baseline async \\
Async $\alpha=1.25$ ($U=16$) & 3 & \textbf{58.1\%} (13) & 85.7 & Beats $\alpha=1$ on $3/3$ seeds \\
Async $\alpha=1.0$, Rebuild / Cen. & 2 / 3 & 56.6 / 57.8\% (11/13) & 77.8 / 84.4 & No KV gain; cen.\ matches $\alpha=1.25$ \\
Async PPO clip & 2 & 56.6\% (4) & 77.4 & Over-shortens thinking chains \\
\bottomrule
\end{tabular}
\end{table}

\subsection{Pillar 3: 64k Multi-Turn Agents (Terminal-Bench 2.1)}
\label{sec:tmax4k}
Table~\ref{tab:tmax4k_summary} summarizes the 64k-context agent suite (valid-only primary metric; full missing-data bounds, task CIs, and archive provenance in Table~\ref{tab:tmax4k} and Appendix~\ref{app:v2-tb21}). Live $\alpha=1$ matches synchronous distillation at both $U=4$ and $U=16$ while running over $6\times$ faster. Notably, the update interval governs whether stale $\alpha=0$ fails visibly: at $U=4$, uncentered $\alpha=0$ remains healthy ($27.3\%$), but at $U=16$ it collapses to \textbf{$5.5\%$} ($-19.5$ pp vs.\ $\alpha=1$, mismatch $472\times$). Score centering dampens that $U=16$ collapse to $21.9\%$, yet still trails uncentered $\alpha=1$, lengthens trajectories by $+17.7\%$, and slows steps by $+28.4\%$. (Pillar~3 tests $\alpha\in\{0,1\}$; $\alpha=1.25$ is left for future work.)

\begin{table}[!htbp]
\centering
\footnotesize
\setlength{\tabcolsep}{5pt}
\caption{\textbf{64k agent summary (TB2.1, $8\times$H200): $U=16$ exposes uncentered $\alpha=0$ collapse.} Teacher $44.2\%$, prior base $20.1\%$. Full audited metrics, per-seed scores, and Manski bounds appear in Table~\ref{tab:tmax4k} (Appendix~\ref{app:v2-tables}).}
\label{tab:tmax4k_summary}
\begin{tabular}{@{}lccll@{}}
\toprule
Arm & Valid (\%) & Step (s) & Speedup & Key takeaway \\
\midrule
Sync, $\alpha=1$ ($U=1$) & \textbf{25.9} & 573.9 & $1.00\times$ & $93.9\%$ barrier wait \\
Async $\alpha=1$, $U=4$ (3-seed) & \textbf{25.7} & \textbf{91.0} & \textbf{6.31$\times$} & Matches sync \\
Async $\alpha=0$, $U=4$ (unc.) & 27.3 & --- & --- & Small $U$ masks failure \\
Async $\alpha=1$, $U=16$ (unc.) & 25.0 & \textbf{94.7} & \textbf{6.06$\times$} & Healthy at large $U$ \\
Async $\alpha=0$, $U=16$ (unc.) & \textbf{5.5} & --- & --- & Collapses ($-19.5$ pp, $472\times$ gap) \\
Async $\alpha=0$, $U=16$ (cen.) & 21.9 & 121.6 & $4.72\times$ & Dampens collapse; $+28.4\%$ slower \\
\bottomrule
\end{tabular}
\end{table}

\section{Mechanism: Why the Advantage Baseline Governs Stability}
\label{sec:mechanism}

\subsection{KL Repulsion, Proximal Anchoring, and Learning-Rate Shift}
\label{sec:kl-mech}
\begin{figure}[!htbp]
\centering
\begin{tikzpicture}
\begin{axis}[
  width=0.47\textwidth,
  height=4.4cm,
  ymode=log,
  ymin=8e-4, ymax=3,
  xmin=-0.1, xmax=2.1,
  xtick={0,0.25,0.5,0.75,1.0,1.25,1.5,2.0},
  xticklabels={0,.25,.5,.75,1,1.25,1.5,2},
  xlabel={Advantage baseline coefficient $\alpha$},
  ylabel={Post-step-50 median \texttt{sc\_drift\_share}},
  grid=major,
  grid style={dashed, gray!25},
  tick label style={font=\scriptsize},
  label style={font=\footnotesize},
  title={(\textbf{a}) Drift Cliff at $\alpha=1$ ($569\times$)},
  title style={font=\footnotesize\bfseries},
  legend style={font=\tiny, at={(0.98,0.98)}, anchor=north east, draw=gray!40}
]
  \addplot[AccentOrange, thick, mark=*, mark size=2pt] coordinates {
    (0.0,0.89867)(0.25,0.60664)(0.5,0.14955)(0.75,0.02036)(1.0,0.00280)(1.25,0.00180)(1.5,0.00207)(2.0,0.00158)
  };
  \addlegendentry{Median drift share}
  \addplot[AccentTeal, dashed, thick] coordinates {(1.0,8e-4)(1.0,3)};
  \node[font=\tiny\bfseries, color=AccentTeal, anchor=west] at (axis cs:1.03,0.035) {$\alpha=1$ boundary};
\end{axis}
\end{tikzpicture}
\hfill
\begin{tikzpicture}
\begin{axis}[
  width=0.47\textwidth,
  height=4.4cm,
  ymode=log,
  ymin=8e-6, ymax=3e-2,
  xmin=-0.1, xmax=2.1,
  xtick={0,0.25,0.5,0.75,1.0,1.25,1.5,2.0},
  xticklabels={0,.25,.5,.75,1,1.25,1.5,2},
  xlabel={Advantage baseline coefficient $\alpha$},
  ylabel={Post-step-50 mean $|\texttt{sc\_correction}|$},
  grid=major,
  grid style={dashed, gray!25},
  tick label style={font=\scriptsize},
  label style={font=\footnotesize},
  title={(\textbf{b}) Correction Magnitude ($655\times$)},
  title style={font=\footnotesize\bfseries},
  legend style={font=\tiny, at={(0.98,0.98)}, anchor=north east, draw=gray!40}
]
  \addplot[AccentBlue, thick, mark=square*, mark size=2pt] coordinates {
    (0.0,0.012446)(0.25,0.009578)(0.5,0.001809)(0.75,0.001204)(1.0,0.000148)(1.25,0.000076)(1.5,0.000046)(2.0,0.000019)
  };
  \addlegendentry{Mean $|\mathrm{corr}|$}
  \addplot[AccentTeal, dashed, thick] coordinates {(1.0,8e-6)(1.0,3e-2)};
  \node[font=\tiny\bfseries, color=AccentOrange, anchor=south west] at (axis cs:0.0,0.00015) {$\alpha<1$: 67--454 caps ($s1234$)};
  \node[font=\tiny\bfseries, color=AccentTeal, anchor=south east] at (axis cs:2.04,0.00055) {$\alpha\ge1$: 13--20 caps ($s1234$)};
\end{axis}
\end{tikzpicture}
\caption{\textbf{Quantitative phase cliff at $\alpha=1.00$.} Pair~1 8-point $\alpha$ sweep ($\mathrm{LR}=10^{-6}$, $U=16$, \texttt{in\_place}, $s1234$; $N=229$ updates in steps 50--278; run assignments in Appendix~\ref{app:v2-nodes}). (\textbf{a}) Median \texttt{sc\_drift\_share} drops $569\times$ ($0.8987\to0.0016$, flattening at $0.0016$--$0.0021$ for $\alpha\ge1.25$). (\textbf{b}) Mean $|\texttt{sc\_correction}|$ drops strictly monotonically by $655\times$ ($0.01245\to0.000019$). Rare single-step spikes still occur at $\alpha=1$ (Table~\ref{tab:p1_drift}), making medians and eval caps more informative than peaks.}
\label{fig:alpha_phase}
\end{figure}
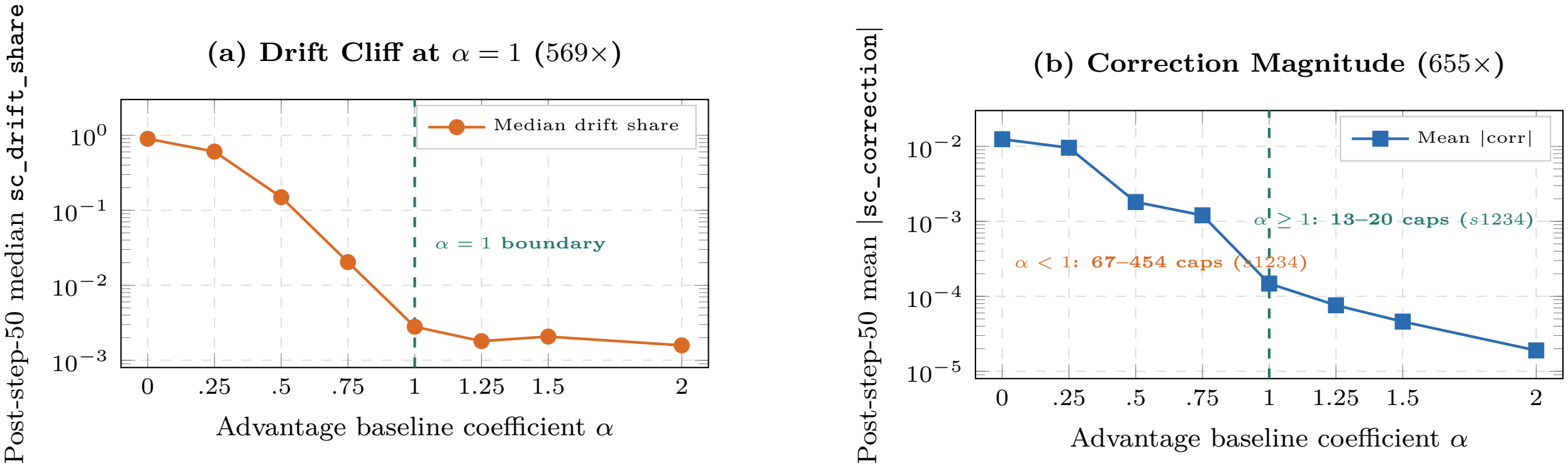

Equation~\eqref{eq:kl-decomp} predicts that off-policy drift should fall sharply once $\alpha$ crosses $1$. Figure~\ref{fig:alpha_phase} confirms this on Pair~1: median drift drops \textbf{$569\times$} across $\alpha\in[0,2]$, and the centering correction norm decays monotonically by $655\times$ (full 13-row table in Table~\ref{tab:p1_drift}, Appendix~\ref{app:v2-tables}). On Pair~2, drift decays monotonically as well ($10.3\times$ median, $25.8\times$ mean), though truncations already stabilize by $\alpha=0.5$.

Raising the learning rate inside the exact same pipeline shifts stability further above unity (Table~\ref{tab:lr_summary}; full 10-column diagnostics in Table~\ref{tab:lr3e6}). At $\mathrm{LR}=10^{-5}$, $\alpha=1.0$ surges in drift and crashes mid-epoch (@186: $57.3\%$, $85$ trunc.), whereas $\alpha=2.0$ cuts drift $18.8\times$, averts the mid-epoch crash ($+7.3$ pp, $6.1\times$ fewer trunc.), and ties at @279 with $4.9\times$ fewer truncations. One anomaly merits flagging: at $\mathrm{LR}=3\times10^{-6}$, $\alpha=2.0$ achieves $17.0\times$ lower median drift yet dips transiently at @186 ($59.8\%$, $130$ trunc.) before recovering, showing that low median drift alone does not rule out brief spikes.

\begin{table}[!htbp]
\centering
\footnotesize
\setlength{\tabcolsep}{5.5pt}
\caption{\textbf{Higher learning rates push stability toward $\alpha=2.0$ (single-seed Pair~1 controls).} Full drift, correction, and KL diagnostics appear in Table~\ref{tab:lr3e6} (Appendix~\ref{app:v2-tables}).}
\label{tab:lr_summary}
\begin{tabular}{@{}lrccc@{}}
\toprule
$\mathrm{LR}$ & $\alpha$ & @186 (trunc.) & @279 (trunc.) & Med.\ drift \\
\midrule
$3\times10^{-6}$ & 1.00 & 66.3\% (23) & 66.3\% (22) & 0.142 \\
$3\times10^{-6}$ & 1.25 & \textbf{66.6\%} (14) & 65.7\% (17) & 0.016 \\
$3\times10^{-6}$ & 2.00 & 59.8\% (\textbf{130}) & \textbf{67.4\%} (42) & \textbf{0.008} \\
\midrule
$10^{-5}$ & 1.00 & \textbf{57.3\%} (\textbf{85}) & 65.0\% (\textbf{73}) & 2.712 \\
$10^{-5}$ & 2.00 & \textbf{64.5\%} (\textbf{14}) & \textbf{65.1\%} (\textbf{15}) & \textbf{0.144} \\
\bottomrule
\end{tabular}
\end{table}

\subsection{Why KV Reconstruction Fails to Cure Stale Advantages}
\label{sec:cache-policy}
Decoupling KV policy in both regimes confirms that rollout attention state is secondary. At $\alpha=1$, rebuilding KV caches yields no reliable accuracy gain over retaining them ($+0.15$ pp on Pair~1, $-0.56$ pp on Pair~2; Table~\ref{tab:v2_seed_stats}). At $\alpha=0$, rebuilding KV leaves off-policy drift virtually unchanged on both pairs, still allows Pair~1's mid-epoch crash, inflates final Pair~1 truncations to $283$ ($20\times$ live $\alpha=1$), and preserves $49$ truncations and $+44\%$--$49\%$ length bloat on Pair~2. This aligns with our legacy $\mathrm{LR}=10^{-5}$ archive, where divergence arose \emph{before} the first weight broadcast (Table~\ref{tab:alpha_sweep}; reconciled in Appendix~\ref{app:roadmap} \textbf{M1}).

\subsection{Secondary Design Choices: Centering, Importance Weighting, and PPO}
\label{sec:corrections}
Three remaining ablations reinforce our simple default recipe:
\begin{itemize}
  \item \textbf{Score centering.} At $\alpha=0$, centering exhibits a sharp sign flip: it dampens extreme $U=16$ collapse on 64k agents (Table~\ref{tab:tmax4k_summary}) and legacy $\mathrm{LR}=10^{-5}$ sweeps (\textbf{M2}), yet degrades both $\mathrm{LR}=10^{-6}$ math pairs to their worst final scores. At $\alpha=1$, centering is roughly neutral on math and costs $-1.48$ pp on 64k agents, so we leave it off by default (boundary-recovery analysis in Appendix~\ref{app:centering}).
  \item \textbf{Truncated importance sampling ($w=\min(p/q,2)$).} Exact ratios carry weight variance $\chi^2(p\parallel q)$, whereas TIS caps $\operatorname{Var}_q(w)\le 1$ with omitted mass $D=\sum_v(p(v)-2q(v))_+\le 2\KL(q\parallel p)$ (Appendix~\ref{sec:theory_is}). Removing the outer weight ($w=1$) amplifies median drift $1{,}644\times$ on Pair~1 and lowers accuracy by $-1.86$ pp (echoing legacy Table~\ref{tab:unit125}; \textbf{M3}).
  \item \textbf{PPO clipping.} Unfused PPO clipping runs faster and ties on non-thinking math, but shortens \texttt{<think>} chains and loses $-1.66$ pp on thinking math.
\end{itemize}

\section{Recipe and System Speedups}
\label{sec:recipe}

\begin{recipebox}[AccentTeal]{Default Minimal LiveOPD Recipe (Single-Pass, 1 Teacher Score/Token)}
\vspace{-2pt}
{\footnotesize
\begin{equation*}
  \mathcal{L}(\theta) = -\frac{1}{|I(\mathcal{B})|}\sum_{i\in I(\mathcal{B})}\sg\!\left[\underbrace{\min\!\left(\frac{p_i}{q_i},\, 2\right)}_{\text{TIS weight}} \cdot \underbrace{\bigl(\log t_i - \alpha\log p_i - (1-\alpha)\log q_i\bigr)}_{A_\alpha}\right]\log p_\theta(y_i\mid x_i).
\end{equation*}
\vspace{-4pt}
\resizebox{\textwidth}{!}{%
\begin{tabular}{@{}ll@{\quad}ll@{}}
\textbf{Advantage baseline} & $\alpha=1.25$ (math, $\mathrm{LR}=10^{-6}$); $\alpha=1.0$ (64k agents) & \textbf{Rollout KV cache} & Retain (\texttt{in\_place}); no rebuild \\
\textbf{Importance weight} & TIS, $w=\min(p/q,2)$ (no PPO clip, not $w=1$) & \textbf{Score centering} & Off \\
\textbf{Teacher feedback} & 1 scalar $\log t(y)$ per sampled token & \textbf{Sync gap \& pass} & $U=4$--$16$, fused 1-pass, const.\ $\mathrm{LR}=10^{-6}$ \\
\end{tabular}}}
\end{recipebox}

Table~\ref{tab:h200_perf} reports $8\times$H200 speedups (full breakdown including centering, rebuild, and PPO timings appears in Table~\ref{tab:h200_full}, Appendix~\ref{app:v2-tables}). On 7k math, asynchronous execution slashes barrier waits by $3.5\times$ for $2.12\times$--$2.25\times$ end-to-end speedup; on 64k agents, heavier multi-turn straggler waits ($93.9\%$) unlock $6.06\times$--$6.31\times$ speedup. In both cases, training throughput stays nearly constant, and shrinking $U$ from $16$ to $4$ preserves full speed while cutting drift.

\begin{table}[!htbp]
\centering
\footnotesize
\setlength{\tabcolsep}{5.5pt}
\caption{\textbf{Retained-KV async speeds up 7k math by $2.1\times$--$2.3\times$ and 64k agents by $6.1\times$--$6.3\times$.} Measured on $8\times$H200 GPUs (math and agent rows are separate suites). Complete rows in Table~\ref{tab:h200_full}.}
\label{tab:h200_perf}
\begin{tabular}{@{}llrrrr@{}}
\toprule
Suite & Arm & Step (s) & Wait share & Train (s) & Speedup \\
\midrule
Math 7k & Sync, $\alpha=1$ ($U=1$) & 112.9 & 76.5\% & 26.5 & $1.00\times$ \\
Math 7k & Async, $\alpha=1$ ($U=16$) & \textbf{51.5} & 47.7\% & 26.9 & \textbf{2.19$\times$} \\
Math 7k & Async, $\alpha=1$ ($U=4$) & \textbf{50.2} & 47.4\% & 26.4 & \textbf{2.25$\times$} \\
Math 7k & Async, $\alpha=1.25$ ($U=16$) & 53.2 & 49.6\% & 26.8 & $2.12\times$ \\
\midrule
Agents 64k & Sync, $\alpha=1$ ($U=1$) & 573.9 & 93.9\% & 28.2 & $1.00\times$ \\
Agents 64k & Async, $\alpha=1$ ($U=4$) & \textbf{91.0} & 62.2\% & 27.6 & \textbf{6.31$\times$} \\
Agents 64k & Async, $\alpha=1$ ($U=16$) & \textbf{94.7} & 63.7\% & 27.5 & \textbf{6.06$\times$} \\
Agents 64k & Async, $\alpha=0$ (centered) & 121.6 & 75.2\% & 30.1 & $4.72\times$ \\
\bottomrule
\end{tabular}
\end{table}

\section{Limitations}
\label{sec:discussion}
Teacher knowledge novelty sets the recovery ceiling~\citep{li2026rethinking} ($67\%$--$89\%$ on RL-teacher math vs.\ $\sim21\%$ same-pipeline legacy; $20\%$--$24\%$ on 64k agents), while advantage freshness governs stability. Four limitations scope these claims:
\begin{itemize}
  \item \textbf{Sample size and missing cells.} Several controls remain single-seed (including the $2\times2$ sync/async blocks and higher-LR runs). Pair~2 $\alpha\in\{0.25,0.75\}$ and 64k agent $\alpha=1.25$ are not yet run. (Full cluster configuration and step-0 backend drift diagnostics appear in Appendix~\ref{app:v2-nodes}.)
  \item \textbf{Theory-to-practice gaps.} Equation~\eqref{eq:kl-decomp} assumes exact ratios, full-vocabulary sums, and i.i.d.\ draws; TIS capping, top-$128$ tail centering, and async completion queues relax those assumptions, and neither the $w=1$ drift spike nor the centering sign flip yet has a closed-form explanation.
  \item \textbf{Agent harness gaps.} TB2.1 runs record $1$--$8$ missing task rewards, the prior base score lacks an archived per-task file, uncentered $U=4/16$ sampler rows come from pre-manifest archives, and task intervals omit training-seed variance.
  \item \textbf{Legacy archive differences.} Earlier $\mathrm{LR}=10^{-5}$ sweeps use a different teacher, format, and length cap, making cross-study comparisons directional only (Table~\ref{tab:reconciliation}).
\end{itemize}

\section{Related Work}
\label{sec:related}

\paragraph{Positioning relative to AsyncOPD.}
Closest to our work is AsyncOPD~\citep{kang2026asyncopd}, which shows that teacher-weighted forward KL tolerates stale rollouts better than student-weighted reverse KL, that recomputing the reverse-KL signal under the current student outperforms clipped PPO-style surrogates, and that finite teacher-score caches benefit from multi-sample Monte Carlo (64 cached actions per prefix in its main comparison; also testing 1), reconstructing attention KV state on resume ($1.6\times$--$3.8\times$ throughput speedup). Table~\ref{tab:vs_asyncopd} contrasts AsyncOPD with LiveOPD. An important empirical gap remains: our study does not run a matched $\mathrm{LR}=10^{-6}$ head-to-head against forward KL or multi-sample teacher caching, trading higher single-token variance for strictly one teacher scalar per sampled token and zero extra cache memory (we flag that comparison for future work).

\begin{table}[!htbp]
\centering
\footnotesize
\setlength{\tabcolsep}{4pt}
\caption{\textbf{LiveOPD complements AsyncOPD~\citep{kang2026asyncopd} under a single-pass, 1-token reverse-KL budget.}}
\label{tab:vs_asyncopd}
\resizebox{\textwidth}{!}{%
\begin{tabular}{@{}p{2.55cm}p{5.55cm}p{7.1cm}@{}}
\toprule
Dimension & AsyncOPD~\citep{kang2026asyncopd} & LiveOPD (this work) \\
\midrule
Core question & How stale can OPD be? Forward vs.\ reverse KL and teacher-cache variance & What must stay current in single-pass, 1-token reverse-KL async OPD \\
Teacher feedback & Finite teacher cache; multi-sample MC (64 cached actions/prefix; also tests 1) & Strictly 1 scalar $\log t(y)$ per sampled token; live $\log p(y)$ computed inside the existing training pass \\
Objective / theory & Binary current vs.\ rollout advantage; unclipped ratios on math & Continuous $A_\alpha$ family with exact KL decomposition (Eq.~\ref{eq:kl-decomp}): repulsion ($\alpha<1$), cancellation ($\alpha=1$), proximal anchor ($\alpha>1$) \\
$\alpha$ sweep \& LR coupling & $\alpha\in\{0,1\}$ only & Full $\alpha\in[0,2]$ sweep: $569\times$ cliff on Pair~1 ($\alpha=0.5$ plateau on Pair~2); $\alpha=1.25$ at $\mathrm{LR}=10^{-6}$ ($2\times2$ DiD $+1.53$ pp, $n=1$/pair); higher $\mathrm{LR}$ shifts stability toward $\alpha=2.0$ \\
Failure mode & Stale reverse-KL degradation under async updates & Delayed bimodal oscillation, mid-checkpoint traps, and truncation bloat at $\mathrm{LR}=10^{-6}$; pre-broadcast divergence in legacy $\mathrm{LR}=10^{-5}$ sweeps \\
KV cache policy & Reconstructs attention KV state on resume (like AReaL) & Decouples KV policy in \emph{both} regimes: parity at $\alpha=1$ ($+0.15$ pp P1, $-0.56$ pp P2), fails to cure collapse or bloat at $\alpha=0$ \\
Domains \& speedup & Math reasoning; $1.6\times$--$3.8\times$ throughput speedup & Non-thinking math ($2.19\times$ at $U=16$, $2.25\times$ at $U=4$, $2.12\times$ at $\alpha=1.25$), \texttt{<think>} math ($2\times2$ sync/async block), and 64k TB2.1 agents ($6.06\times$--$6.31\times$; $U=4$ vs.\ $U=16$ threshold) \\
\bottomrule
\end{tabular}}
\end{table}

\paragraph{Score centering, trust-region blending, and length inflation.}
Our diagnostic stack (\texttt{sc\_drift\_share}, \texttt{sc\_correction}) builds directly on score centering~\citep{score_centering_2026}, which subtracts an expected-score baseline to stabilize off-policy RL, and recent analyses of its limits under distribution shift~\citep{liu2026driftdistance,bai2026rsc,han2026baselines}. Empirically, we find that centering at $\alpha=0$ is sharply regime-dependent: it dampens extreme $U=16$ collapse on 64k agents (at $+28.4\%$ step time) yet degrades both $\mathrm{LR}=10^{-6}$ math pairs to their worst @279 scores. For $\alpha>1$, the induced target $u_\alpha\propto t^{1/\alpha}q^{1-1/\alpha}$ relates conceptually to trust-region behavior blending between teacher and student policies~\citep{plyusov2026blending}. Finally, the length bloat and delayed truncation spikes we observe below $\alpha=1$ connect to recent studies of EOS disagreement, length inflation, and termination-aware distillation~\citep{yang2026eos,zhang2026dynamics,luo2026demystifying,he2026termination}.

\paragraph{What does mismatch measure?}
\citet{yu2026mismatch} study how quantization, staleness, and weight noise alter visited prefixes. \citet{chen2026fopd} decompose long-horizon instability into rollout drift and supervision drift, combining freshness weighting with a rollout penalty and adaptive buffer updates. Rather than buffer-level reweighting, LiveOPD isolates a token-level advantage sign flip at fixed $U=16$ on math and varies $U\in\{4,16\}$ on both Pair~1 math and 64k multi-turn agents, showing that single-checkpoint accuracy and raw mismatch hide delayed oscillation and 32k truncation.

\paragraph{What survives a weight update?}
Long generations routinely span multiple optimizer steps~\citep{kimiteam2025k15}. AReaL~\citep{fu2025areal} reconstructs KV state under decoupled PPO with staleness-enhanced clipping ($2.77\times$ speedup on async RL), while PipelineRL~\citep{piche2025pipelinerl} retains KV state in flight ($\sim 2\times$ speedup) and tracks policy shift. Our measurements show that refreshing $\log p$ on a saved prefix and rebuilding rollout KV state are separable choices; on 64k agents, synchronous barrier waits reach $93.9\%$ of step time (vs.\ $76.5\%$ on 7k math), explaining why retained-KV async yields $>6\times$ speedup there compared to $2.2\times$ on math.

\paragraph{When should a trajectory enter training?}
Agent distillation methods control turn depth~\citep{zhou2026turnopd}, cache teacher scores~\citep{he2026sweopd}, replay prefixes~\citep{hou2026careopd}, select turns~\citep{wang2026divopd}, train on completed segments~\citep{zhu2026streamingopd}, abort low-compatibility generations~\citep{chen2026flashopd}, or filter versions in self-distillation~\citep{wu2026asyncopsd}. Our main runs train on completed episodes from one teacher scoring queue.

\paragraph{When does OPD work at all?}
\citet{li2026rethinking} show under synchronous \texttt{verl} OPD (top-$k=16$, $200$ steps, $\mathrm{LR}=10^{-6}$, cap $7{,}168$, \texttt{avg@16} on 3 benchmarks without MATH500) that RL-trained teachers raise gap recovery from $15.6\%$ to $58.6\%$ on Qwen3-4B$\to$1.7B and already exceed $80\%$ on \texttt{JustRL-1.5B}$\to$\texttt{R1-Distill-1.5B}~\citep{he2025justrl,deepseek2025r1}, with sampled-token loss matching top-$k=16$. We adopt their $\mathrm{LR}=10^{-6}$, $7{,}168$-cap, \verb|\boxed{}| setup (adding MATH500 for Pair~1 and running $279$ updates) and extend it to asynchronous math and 64k multi-turn Terminal-Bench~2.1 agents.

\section{Conclusion and Future Work}
\label{sec:conclusion}
In single-pass, one-token reverse-KL asynchronous OPD, the advantage baseline, not the rollout KV cache, determines stability. Keeping the student probability live inside the advantage ($\alpha\ge1$) eliminates KL repulsion from the sampling policy, prevents delayed oscillation and truncation bloat, and unlocks retained-KV asynchronous speedups across math and 64k multi-turn agents.

\paragraph{Future work.}
A natural next step is extending LiveOPD to multi-teacher on-policy distillation (MOPD)~\citep{xu2026deltamopd}, where specialized domain teachers supervise one shared student asynchronously. Because each prefix still stores a single teacher scalar per sampled token, keeping the advantage live extends directly while opening new questions around heterogeneous staleness and balancing fast and slow teacher queues.

{\small\setlength{\bibsep}{1.5pt}
\bibliographystyle{icml2026}
\bibliography{main}
}

\clearpage
\appendix
\section{Appendix Roadmap, Terminology Bridge, and Legacy Reconciliation}
\label{app:roadmap}

The appendices serve the \textbf{60-run main study} ($55$ runs at $\mathrm{LR}=10^{-6}$ plus $5$ $\mathrm{LR}\in\{3\times10^{-6},10^{-5}\}$ controls across RL-teacher math Pairs~1--2, and 64k multi-turn Terminal-Bench~2.1), alongside theoretical proofs and compact summaries of the earlier \textbf{legacy same-pipeline archive} (\texttt{Qwen3-8B/14B}$\to$\texttt{Qwen3-1.7B}, \texttt{Answer:} prompt, $30{,}720$-token cap, predominantly $\mathrm{LR}=10^{-5}$). Full legacy logs are retained in the repository history. Table~\ref{tab:app_roadmap} indexes the four appendices.

\begin{table}[!htbp]
\centering
\footnotesize
\setlength{\tabcolsep}{4.5pt}
\caption{\textbf{Guide to the appendices.} Lean four-appendix layout backing the 60-run main study, proofs, centering theory, and key legacy comparisons.}
\label{tab:app_roadmap}
\begin{tabular}{@{}l>{\raggedright\arraybackslash}p{3.5cm}>{\raggedright\arraybackslash}p{2.3cm}>{\raggedright\arraybackslash}p{6.5cm}@{}}
\toprule
App. & Contents & Study / LR & Key results and connection to main text \\
\midrule
\ref{app:roadmap} & Roadmap, bridge \& legacy tables & Both & Terminology bridge, \textbf{M1}--\textbf{M4} reconciliation, and compact legacy Tables~\ref{tab:alpha_sweep}--\ref{tab:unit125} \\
\ref{app:v2-protocol} & 60-run protocol, complete tables, provenance & Main ($10^{-6}$--$10^{-5}$) & Hyperparams, diagnostic formulas, node glossary, seed-level stats, and full per-run Tables~\ref{tab:p1_main}--\ref{tab:h200_full} \\
\ref{app:derivation} & Fixed-prefix proofs \& scope & Theory & Eq.~\eqref{eq:kl-decomp} proof, $u_\alpha$, Propositions~\ref{prop:sc_opd}--\ref{prop:draw}, TIS cap bias, PPO clipping, episode batching \\
\ref{app:centering} & Score centering theory & Theory & $\Delta_{\mathrm{SC}}$ bound, Lemma~\ref{lem:eos_recovery}, and top-$128$ tail estimator \\
\bottomrule
\end{tabular}
\end{table}

\paragraph{Terminology and notation bridge.}
Legacy summary tables below retain their original arm labels for audit traceability. Table~\ref{tab:term_bridge} maps those labels to the 60-run main-body vocabulary and disambiguates the symbol $d$.

\begin{table}[!htbp]
\centering
\footnotesize
\setlength{\tabcolsep}{4.5pt}
\caption{\textbf{Terminology and symbol bridge between the main body and legacy summaries.}}
\label{tab:term_bridge}
\begin{tabular}{@{}>{\raggedright\arraybackslash}p{3.5cm}>{\raggedright\arraybackslash}p{3.5cm}>{\raggedright\arraybackslash}p{7.1cm}@{}}
\toprule
Main body (60-run study) & Legacy labels & Meaning / disambiguation \\
\midrule
\texttt{async\_a1} ($\alpha=1$) & $\mathsf{Train}$ & Trainer-baseline asynchronous OPD, \texttt{in\_place} KV, TIS cap $2$, uncentered \\
\texttt{async\_a0} ($\alpha=0$) & $\mathsf{Draw}$ & Sampler-baseline asynchronous OPD, \texttt{in\_place} KV, TIS cap $2$, uncentered \\
\texttt{async\_R} / \texttt{async\_a0\_R} & $\mathsf{Train}_{\mathrm{R}}$ / $\mathsf{Draw}_{\mathrm{R}}$ & Same arms with KV reconstruction on resume (\texttt{retract} / Rebuild) \\
\texttt{async\_C} / \texttt{async\_a0\_C} & $\mathsf{Train}_{\mathrm{C}}$ / $\mathsf{Draw}_{\mathrm{C}}$ & Same arms with approximate top-$128$ + tail score centering \\
\texttt{in\_place} / \texttt{retract} & Retain / Rebuild & Rollout KV cache policy across weight broadcasts \\
\texttt{async\_unit\_a125} ($w=1$) & Unit (Table~\ref{tab:unit125}) & $\alpha=1.25$ with outer importance weight stripped ($w=1$) \\
$d = \log(p/q)$ & $d$ & Signed per-token log-probability shift in $A_\alpha = a - (\alpha-1)d$ (Eq.~\ref{eq:advantage}) \\
$\text{mean}\,|d|$ / $d_j$ / $d_{16}$ & $d_j$, $d_{16}$, ``Gap'' & Batch-averaged $|\log p - \log q|$ in nats ($d_{16}$ = batch 16, pre-broadcast); TB2.1 prose calls this mismatch \\
Drift-gate $d_i$ & $d_i$ (legacy $U=34$) & Nonnegative per-token KL proxy used only in the legacy $U=34$ heuristic drift gate \\
$r$ (3-way overload) & $r$, $r_v$, step $r$ & Importance ratio $r(y)=p/q$ (Eq.~\ref{eq:kl-decomp}), centering residual $r_v$ (Eq.~\ref{eq:v2-residual}), or rollout step index $r=0\text{--}278$ (context specifies which) \\
\bottomrule
\end{tabular}
\end{table}

\paragraph{Reconciliation of cross-study divergences (M1--M4).}
Four headline patterns differ between the 60-run main study and the legacy archive. Table~\ref{tab:reconciliation} documents each divergence explicitly so readers do not read a single-regime outcome as universal.

\begin{table}[!htbp]
\centering
\footnotesize
\setlength{\tabcolsep}{4pt}
\caption{\textbf{Reconciliation of apparent contradictions between the 60-run study and legacy archive.}}
\label{tab:reconciliation}
\begin{tabular}{@{}>{\raggedright\arraybackslash}p{1.8cm}>{\raggedright\arraybackslash}p{4.3cm}>{\raggedright\arraybackslash}p{4.3cm}>{\raggedright\arraybackslash}p{4.1cm}@{}}
\toprule
Issue & 60-run study ($\mathrm{LR}=10^{-6}$ unless noted) & Legacy archive ($\mathrm{LR}=10^{-5}$ unless noted) & Synthesis / limit of claim \\
\midrule
\textbf{M1:} KV rebuild at $\alpha=0$ & Pair~1 (\texttt{N2}, $s1234$): \texttt{a0\_R} drift $0.904$ vs.\ $0.899$; caps $534$ (@93) / $283$ (@279) vs.\ $454$/$100$; @279 $67.84\%$ vs.\ $66.59\%$ ($+1.25$ pp). 3-seed \texttt{a0}: $63.30\pm3.17\%$ ($141.3$ caps). Pair~2 (2-seed \texttt{a0}: $55.50\pm0.66\%$, $60.0$ caps); \texttt{GB2} \texttt{a0\_R} caps $49$ vs.\ $58$ ($+0.63$ pp). & Legacy $U=16$ archive ($s1234$, \texttt{N2} vs.\ \texttt{R3}): $d_{16}=4.52$ vs.\ $4.59$, train truncs $8{,}099$ vs.\ $8{,}567$, yet eval MATH500 $+24.750$ pp ($67.45\%$ vs.\ $42.70\%$), AIME $+5.313$ pp, caps $55$ vs.\ $4{,}960$. & Rebuild never fixes pre-broadcast drift or training truncations. Legacy eval jump is node/software-confounded (\texttt{N2}/\texttt{R3}); on same-node $\mathrm{LR}=10^{-6}$ pairs, rebuild still fails to eliminate @186 drops or $2.6\times$--$20\times$ caps. \\
\midrule
\textbf{M2:} Centering at $\alpha=0$ & \emph{Math:} \texttt{a0\_C} is the \textbf{worst @279 run} on both Pair~1 ($60.77\%$, $-5.82$ pp vs.\ \texttt{a0}) and Pair~2 ($53.68\%$, $-2.29$ pp, $78$ vs.\ $58$ caps). \emph{TB2.1 $U=16$:} \texttt{sc\_sampler} $21.88\%$ vs.\ uncentered $5.49\%$ ($+16.38$ pp; gap vs.\ $\alpha=1$ shrinks $-19.54\to -1.68$ pp; step $+28.4\%$). \emph{Controls:} \texttt{N2 a1\_u4} ($66.81\%$, $2.25\times$), \texttt{a0\_u4} ($68.76\%$, $82$ caps, $2.20\times$), and \texttt{B300 LR}$=10^{-5}$ $\alpha=2.0$ ($+7.25$ pp at @186). & Legacy $U=16$ (\texttt{N2}/\texttt{R3}): $\mathsf{Draw}_{\mathrm{C}}-\mathsf{Draw}=+26.850$ MATH500 pp (caps $0$ vs.\ $4{,}960$), $+3.542$ AIME pp. Legacy $U=34$: $\alpha=0$ completes at $1.9\%$ vs.\ step-108 stop, while both $\alpha=1$ seeds stop early. & Centering at $\alpha=0$ is \emph{regime-dependent}, not uniformly rescuing: it mitigates extreme multi-turn or $\mathrm{LR}=10^{-5}$ collapse yet degrades final accuracy on both $\mathrm{LR}=10^{-6}$ math pairs (uncentered TB2.1 rows come from pre-manifest archived task logs). \\
\midrule
\textbf{M3:} Outer IS ($w=1$) at $\alpha=1.25$ & Pair~1 (\texttt{B300}, 1 seed $s1234$): median \texttt{sc\_drift\_share} jumps $1{,}644\times$ ($0.00180\to2.95863$), final-step trunc.\ $83.6\%$, @279 drops $-1.86$ pp (AIME24 $-3.96$, AIME25 $-4.17$, M500 $-0.25$ pp). & Table~\ref{tab:unit125} (3 seeds): gap rises $1.29\times$ ($0.0292\to0.0378$ nats), train truncs \emph{fall} ($80\to51/52{,}224$), grad-norm $>1$ rises ($15\to36/408$), AIME $-1.250$ pp (3/3 lower), M500 $-0.050$ pp ($+0.575$ same-node). & Both show AIME degradation without TIS, but the single-seed $\mathrm{LR}=10^{-6}$ run exhibits far larger drift amplification ($1{,}644\times$ vs.\ $1.29\times$) and late truncation. Additional $\mathrm{LR}=10^{-6}$ seeds and raw $|d|$ logs are needed to separate mechanism from seed variance. \\
\midrule
\textbf{M4:} Gap recovery ceiling & \emph{Math $\alpha\ge1$:} Pair~1 $67.3\%$--$72.5\%$ (same-node 3-seed \texttt{a125}: $70.3\%$, $67.04\%$; \texttt{a1}: $69.5\%$); Pair~2 $72.9\%$--$89.0\%$ (3-seed \texttt{a125}: $85.7\%$). \emph{TB2.1 64k:} \texttt{sync\_opd} $24.0\%$, \texttt{uwi4} $22.9\%$, \texttt{uwi16} $20.3\%$ (valid-only). & Legacy 3-ep.\ $\mathrm{LR}=10^{-6}$ (\texttt{Qwen3-8B}$\to$\texttt{1.7B}): MATH500 recovery $20.97\%$ (1 ep.\ $12.8\%$; $\mathrm{LR}=3\times10^{-6}$ 1 ep.\ $22.5\%$). & Only the math RL-teacher pairs clear the $\sim$21\% legacy ceiling ($67.3\%$--$89.0\%$ at $\alpha\ge1$); 64k multi-turn TB2.1 recovery ($20.3\%$--$24.0\%$) remains comparable to the legacy scale. \\
\bottomrule
\end{tabular}
\end{table}

\clearpage
\subsection{Compact Legacy Reference Tables (\texorpdfstring{$\mathrm{LR}=10^{-5}$}{LR=1e-5})}
\label{app:legacy-ref}
For traceability of main-text references to the legacy \texttt{Qwen3-8B}$\to$\texttt{1.7B} pipeline (\texttt{Answer:} prompt, $30{,}720$-token cap, $136$ updates, $U=16$), Tables~\ref{tab:alpha_sweep} and~\ref{tab:unit125} reproduce the cited $\alpha$-sweep and unit-weight ablations.

\begin{table}[!htbp]
\centering
\caption{\textbf{Legacy $\alpha$ sweep: prediction gaps and accuracy on eight H200s ($\mathrm{LR}=10^{-5}$).}
Loop times include waits and exclude startup and evaluation. We count truncations per $17{,}408$ responses and correct answers per 960 and $4{,}000$ trials. Gaps are mean $|\log p-\log q|$ (nats) on batch 16 ($d_{16}$) and all supervised tokens.}
\label{tab:alpha_sweep}
\small
\renewcommand{\arraystretch}{0.93}
\begin{tabular}{@{}rccrrrrrr@{}}
\toprule
Seed & Node & $\alpha$ & Minutes & At limit & $d_{16}$ & Full gap & AIME 2024 & MATH500 \\
\midrule
$1234$ & N2 & $0.00$ & $461.84$ & $8567$ & $4.5858$ & $1.5132$ & $47$ & $1{,}708$ \\
$1234$ & N2 & $0.25$ & $130.99$ & $2110$ & $0.4097$ & $0.5554$ & $52$ & $2{,}298$ \\
$1234$ & N2 & $0.50$ & $43.85$ & $157$ & $0.2258$ & $0.2470$ & $115$ & $2{,}790$ \\
$1234$ & N2 & $0.75$ & $19.16$ & $25$ & $0.1240$ & $0.0707$ & $126$ & $2{,}825$ \\
$1234$ & N2 & $1.00$ & $18.14$ & $21$ & $0.0815$ & $0.0380$ & $127$ & $2{,}797$ \\
$1234$ & N2 & $1.25$ & $17.88$ & $28$ & $0.0699$ & $0.0293$ & $130$ & $2{,}820$ \\
$1234$ & R3 & $1.50$ & $18.17$ & $28$ & $0.0553$ & $0.0261$ & $133$ & $2{,}876$ \\
$1234$ & N2 & $2.00$ & $17.28$ & $26$ & $0.0416$ & $0.0222$ & $130$ & $2{,}857$ \\
\midrule
$1235$ & R3 & $0.00$ & $364.83$ & $6431$ & $4.8089$ & $1.4059$ & $9$ & $1{,}453$ \\
$1235$ & R3 & $0.25$ & $125.82$ & $1959$ & $0.3662$ & $0.5268$ & $72$ & $2{,}403$ \\
$1235$ & R3 & $0.50$ & $54.08$ & $316$ & $0.2029$ & $0.2514$ & $101$ & $2{,}708$ \\
$1235$ & R3 & $0.75$ & $21.12$ & $32$ & $0.1237$ & $0.0771$ & $109$ & $2{,}862$ \\
$1235$ & R3 & $1.00$ & $19.18$ & $21$ & $0.0867$ & $0.0372$ & $116$ & $2{,}796$ \\
$1235$ & R3 & $1.25$ & $18.59$ & $24$ & $0.0699$ & $0.0291$ & $129$ & $2{,}864$ \\
$1235$ & R3 & $1.50$ & $18.11$ & $29$ & $0.0566$ & $0.0263$ & $109$ & $2{,}812$ \\
$1235$ & R3 & $2.00$ & $17.29$ & $19$ & $0.0402$ & $0.0229$ & $118$ & $2{,}859$ \\
\midrule
$1236$ & N2 & $0.00$ & $392.62$ & $7303$ & $4.3813$ & $1.2254$ & $15$ & $1{,}881$ \\
$1236$ & N2 & $0.25$ & $238.90$ & $4324$ & $0.3950$ & $0.3457$ & $34$ & $2{,}249$ \\
$1236$ & N2 & $0.50$ & $54.75$ & $235$ & $0.1998$ & $0.2580$ & $129$ & $2{,}835$ \\
$1236$ & N2 & $0.75$ & $19.75$ & $29$ & $0.1339$ & $0.0699$ & $117$ & $2{,}762$ \\
$1236$ & N2 & $1.00$ & $18.03$ & $24$ & $0.0965$ & $0.0371$ & $117$ & $2{,}836$ \\
$1236$ & N2 & $1.25$ & $17.75$ & $28$ & $0.0668$ & $0.0293$ & $121$ & $2{,}856$ \\
$1236$ & N2 & $1.50$ & $18.18$ & $33$ & $0.0571$ & $0.0254$ & $129$ & $2{,}849$ \\
$1236$ & N2 & $2.00$ & $16.84$ & $25$ & $0.0425$ & $0.0223$ & $125$ & $2{,}902$ \\
\bottomrule
\end{tabular}
\end{table}

\begin{table}[!htbp]
\centering
\caption{\textbf{Legacy capped and unit weights at $\alpha=1.25$ ($\mathrm{LR}=10^{-5}$).} Each run consumes $17{,}408$ responses. Train counts truncated responses. Gap is the token mean of $|d|$ in nats. Grad counts updates with gradient norm above one. Rate is supervised tokens per second in the training loop. The last two columns count correct evaluation attempts.}
\label{tab:unit125}
\small
\setlength{\tabcolsep}{3pt}
\begin{tabular}{@{}rllrrrrrr@{}}
\toprule
Seed & Node & Weight & Train & Gap & Grad & Rate & AIME / 960 & MATH500 / 4,000 \\
\midrule
1234 & N2 & Capped & 28 & 0.02928 & 6 & 32,819 & 130 & 2,820 \\
1234 & N2 & Unit & 17 & 0.03784 & 12 & 33,419 & 119 & 2,846 \\
1235 & R3 & Capped & 24 & 0.02908 & 5 & 31,530 & 129 & 2,864 \\
1235 & N2 & Unit & 18 & 0.03686 & 11 & 33,115 & 111 & 2,812 \\
1236 & N2 & Capped & 28 & 0.02928 & 4 & 32,389 & 121 & 2,856 \\
1236 & N2 & Unit & 16 & 0.03862 & 13 & 33,121 & 114 & 2,876 \\
\bottomrule
\end{tabular}
\end{table}

\clearpage
\section{New-Study Reproducibility, Protocol, and Provenance}
\label{app:v2-protocol}

This appendix summarizes the experimental protocol, metric definitions, cluster layout, statistical intervals, and key data notes for the 60-run math study ($55$ runs at $\mathrm{LR}=10^{-6}$ plus $5$ higher-LR controls in Table~\ref{tab:lr3e6}) and the 64k multi-turn Terminal-Bench~2.1 (\texttt{tmax-4k}) suite. Exact launch scripts, CLI flags, and evaluation harnesses are provided in the accompanying public codebase. Appendices~\ref{app:derivation}--\ref{app:centering} contain proofs and score-centering theory; compact legacy \texttt{Qwen3-8B/14B}$\to$\texttt{1.7B} summaries appear in Appendix~\ref{app:roadmap}.

\subsection{Unified Math Training and Evaluation Protocol (Pairs 1 and 2)}
\label{app:v2-math-proto}

All Pair~1 and Pair~2 runs share the same training and evaluation pipeline (matching \citealp{li2026rethinking}). Table~\ref{tab:v2_hyperparams} summarizes the core settings; full flags and scripts reside in the codebase.

\begin{table}[!htbp]
\centering
\footnotesize
\setlength{\tabcolsep}{5pt}
\caption{Core settings for the 55-run $\mathrm{LR}=10^{-6}$ math study (plus 5 higher-LR controls in Table~\ref{tab:lr3e6}). Exact CLI flags are in the public codebase.}
\label{tab:v2_hyperparams}
\begin{tabular}{@{}p{3.6cm}p{12.0cm}@{}}
\toprule
Setting & Value \\
\midrule
Pair~1 (non-thinking) & Teacher: \texttt{Keven16/Qwen3-4B-Non-Thinking-RL-Math-Step1200}; Student: \texttt{Qwen/Qwen3-1.7B} \\
Pair~2 (\texttt{<think>}) & Teacher: \texttt{hbx/JustRL-DeepSeek-1.5B}; Student: \texttt{deepseek-ai/\allowbreak DeepSeek-R1-Distill-Qwen-1.5B} (untied embeddings/head) \\
Dataset \& ordering & \texttt{dapo-math-17k} ($17{,}917$ prompts), fixed unshuffled order \\
Batch \& schedule & $64$ prompts $\times\,4=256$ responses/step; $1$ epoch ($279$ updates); checkpoints every $93$ steps \\
Rollout \& sampling & Max prompt $1{,}024$, response $7{,}168$ (context $9{,}216$); $T=1.0$, $\text{top-}p=1.0$, fixed rollout seed \\
Sync gap \& KV policy & Async $U\in\{4,16\}$ (Retain / Rebuild KV); Sync $U=1$ \\
Objective & Single-pass sampled-token reverse-KL OPD (1 scalar $\log t(y)$ per token; no entropy/KL penalty, no std norm) \\
Optimizer \& precision & Adam, constant $\mathrm{LR}=10^{-6}$, $(\beta_1,\beta_2)=(0.9,0.999)$, wd $0$, grad clip $1.0$; FP32 grad reduce \& softmax; dropout $0$ \\
Prompt \& grading & \texttt{\{problem\} Please reason step by step, and put your final answer within \textbackslash boxed\{\}.} ; \texttt{verl} boxed grader \\
Eval decoding & SGLang BF16, 32k context, $T=0.7$, $\text{top-}p=0.95$; deterministic per-trial seeds \\
Eval panels & \texttt{aime24} ($30\times16$), \texttt{aime25} ($30\times16$), \texttt{amc23} ($40\times16$), \texttt{math500} ($500\times4$, Pair~1 only); $3{,}600$ / $1{,}600$ total trials \\
Training seeds & $\{1234,1235,1236\}$ (framework RNG and async completion interleaving) \\
\bottomrule
\end{tabular}
\end{table}

\noindent\textbf{Metric definitions (drift, centering, and PPO).}
All non-PPO runs record the sampler's top-$K=128$ tokens $H$ at generation time (tail floor $\epsilon=10^{-6}$). Writing $p_v,q_v$ for trainer and rollout probabilities on $v\in H$ with head masses $p_H=\sum_{v\in H}p_v$ and $q_H=\sum_{v\in H}q_v$, the logged diagnostics are:
\begin{align}
  \rho &= \frac{\max(1 - q_H, \epsilon)}{\max(1 - p_H, \epsilon)}, \label{eq:v2-rho} \\
  r_v &= \begin{cases}
    \min(p_v, c\, q_v) - \min(c\,\rho, 1)\, p_v, & \text{TIS } (c=2.0), \\
    q_v - \rho\, p_v, & \text{unit weight } (w=1),
  \end{cases} \label{eq:v2-residual} \\
  \texttt{sc\_correction} &= \sum_{v \in H} \sg[r_v]\,\log p_\theta(v), \label{eq:v2-corr} \\
  \texttt{center\_norm} &= \Bigl\|r - p \sum_{v \in H} r_v\Bigr\|_2 \quad (v \in H), \qquad
  \texttt{score\_norm} = w \sqrt{\max\!\Bigl(1 - 2p_y + \sum_{v \in H} p_v^2,\, 0\Bigr)}, \label{eq:v2-norms} \\
  \texttt{sc\_drift\_share} &= \frac{\texttt{center\_norm}}{\max(\texttt{score\_norm}, \epsilon)}, \qquad
  \text{mean }|d| = \text{mean}\bigl|\log p(y) - \log q(y)\bigr|. \label{eq:v2-drift-share}
\end{align}
Uncentered runs zero out \texttt{sc\_correction} in the loss while still logging both diagnostics, so they report the exact drift correction omitted. The PPO baseline uses asymmetric clipping $[0.8, 1.28]$ on the sampler baseline $A_0$ (unfused pass).

\subsection{Node Glossary and Hardware Layout}
\label{app:v2-nodes}

Table~\ref{tab:v2_nodes} records cluster GPU layouts and roles. All timing and speedup claims in the main paper use exclusively $8\times$H200 nodes (\texttt{N1/N2/N3}), keeping math 7k (\texttt{N2}, $2/5/1$) strictly separate from 64k agents (\texttt{N1/N2/N3}, $4/3/1$).

\begin{table}[!htbp]
\centering
\scriptsize
\setlength{\tabcolsep}{4pt}
\caption{Cluster node roles and GPU splits (Trainer / Rollout / Teacher). Non-H200 nodes are accuracy-only.}
\label{tab:v2_nodes}
\begin{tabular}{@{}l>{\raggedright\arraybackslash}p{3.0cm}c>{\raggedright\arraybackslash}p{1.6cm}>{\raggedright\arraybackslash}p{5.8cm}@{}}
\toprule
Alias & Suite / Role & Tr/Ro/Te & \texttt{max\_tok} & Hardware / key notes \\
\midrule
\texttt{N1}, \texttt{N3} & TB2.1 (time+acc) & $4/3/1$ & $16{,}384$ & $8\times$H200 \\
\texttt{N2} & P1 \& TB2.1 (time+acc) & $2/5/1$ / $4/3/1$ & $32{,}768$ (P1) & $8\times$H200 (math 7k timing anchor) \\
\texttt{B300} & P1 (acc only) & $2/5/1$ & $32{,}768$ & $8\times$B300 \\
\texttt{GB3} & P1 (acc only) & $1/2/1$ & $32{,}768$ & $4\times$GB300 (TP1, no SP) \\
\texttt{GB2}, \texttt{SRN} & P2 (acc only) & $1/2/1$ & $32{,}768$ & $4\times$GB300 (TP1, no SP; untied 1.5B) \\
\texttt{5090} & P2 (acc only) & $2/4/1$ & $8{,}192$ & $7$ active RTX~5090s (1 excluded); fused attn + recompute \\
\bottomrule
\end{tabular}
\end{table}

\noindent\textbf{\texttt{5090} baseline drift offset.}
Post-step-50 median \texttt{sc\_drift\_share} on \texttt{5090} sits at $0.127$--$0.155$ ($\sim 1{,}400\times$ above \texttt{GB2}/\texttt{SRN}'s $0.00003$--$0.00010$). Step-0 inspection under identical weights and seed traces this to a forward-pass backend numerical mismatch rather than training dynamics: \texttt{5090} starts at \texttt{sc\_drift=0.00158} and \texttt{sc\_tail\_ratio=1.047} (vs.\ $0.00029$ and $0.999$ on \texttt{GB2}/\texttt{SRN}), which amplifies \texttt{center\_norm} and \texttt{sc\_drift\_share} by Eq.~\eqref{eq:v2-drift-share}. Because \texttt{5090} and \texttt{GB2} share the same library versions, the gap stems from architecture/kernel differences (e.g., attention backend, batching, TP/SP, recompute; full configs in the codebase). Do not compare \texttt{5090} drift magnitudes directly against \texttt{GB2} or \texttt{SRN}.

\subsection{Additional Main-Study Diagnostics (Math)}
\label{app:v2-diag}

\begin{itemize}
  \item \textbf{Early $r=33$--$48$ transient vs.\ $1 \bmod 16$ troughs.} Across Pair~1 $U=16$ runs, a shared dip occurs in steps $r=33$--$48$ (mean reward $0.065$--$0.171$), reflecting the fixed unshuffled prompt order rather than a single-arm failure. By contrast, \texttt{async\_a0\_C} suffers four deep $1 \bmod 16$ collapse troughs later in training ($r=81,129,177,241$), and \texttt{async\_unit\_a125} lags again late ($83.6\%$ final-step truncation).
  \item \textbf{PPO clip fractions.} Post-step-50 mean clip fraction (\texttt{async\_ppo}, unfused) is $\approx 0.50\%$ on Pair~1 and $0.98\%$--$1.83\%$ on Pair~2.
  \item \textbf{Timing definitions.} On $8\times$H200 math, step-sum timings (\texttt{sync\_a1} $112.9$, \texttt{sync\_a125} $112.7$, \texttt{async\_a1} $51.5$, \texttt{async\_a1\_u4} $50.2$, \texttt{async\_a0\_u4} $51.3$, \texttt{async\_a125} $53.2$~s/step) match \texttt{wait+train} within $0.08$~s; \texttt{async\_a1} vs.\ \texttt{sync\_a1} gives $2.19\times$ on step sum ($2.17\times$ wall-clock). Full rows appear in Table~\ref{tab:h200_full}.
\end{itemize}

\subsection{Pillar 3 Protocol and Data Notes (64k TB2.1)}
\label{app:v2-tb21}

The agentic suite distills \texttt{Qwen3.6-27B}$\to$\texttt{Qwen3.5-9B} on a fixed $4{,}000$-prompt subset of TMAX-13K ($1$ epoch, $125$ steps, batch $32$, 64k context, $\mathrm{LR}=10^{-6}$, $4/3/1$ split on $8\times$H200) and evaluates on Terminal-Bench~2.1 ($89$ tasks $\times 8 = 712$ trials, $2\times$ timeout). Launch scripts and bootstrap analysis code are in the public codebase.

\noindent\textbf{Missing rewards and reconciliation.}
Core \texttt{avg@8} runs have $1$--$8$ missing rewards out of $712$ (teacher: $11$, base: $7$). Worst-case Manski bounds for \texttt{uwi16 sc\_sampler} minus centered \texttt{uwi16} trainer remain negative ($[-2.25, -0.70]$ pp). Uncentered \texttt{uwi4} ($27.32\%$) and \texttt{uwi16} ($5.49\%$) sampler rows come from pre-manifest archived task logs, and unrounded \texttt{uwi16} mismatch is $0.8351/0.00177 \approx 472\times$ (centered $U=16$: $0.103/0.00190 \approx 54\times$). Independent timing rows for \texttt{uwi16} centered (\texttt{N3}) are marked \texttt{---} in Table~\ref{tab:tmax4k}. Across the three $U=4$ seeds, $13$ of $57$ teacher-solved tasks remain unsolved ($0/160$ student on the top $5$ teacher tasks: \texttt{polyglot-c-py}, \texttt{sqlite-db-truncate}, \texttt{crack-7z-hash}, \texttt{large-scale-text-editing}, and \texttt{sam-cell-seg}).

\subsection{Seed-Level Summary Statistics and Power Limits}
\label{app:v2-stats}

Per-question evaluation JSON files (\texttt{scores.json}) for Pairs~1 and~2 are not archived locally alongside the aggregated CSV curves, so Table~\ref{tab:v2_seed_stats} reports exact seed-level means, sample SDs, and paired Student-$t$ 95\% confidence intervals computed directly from the completed runs in Tables~\ref{tab:p1_main} and~\ref{tab:p2_main}. Because Pair~1 macro-averages $AIME24$ ($30$ problems), $AIME25$ ($30$), $AMC23$ ($40$), and $MATH500$ ($500$) with equal $1/4$ weight (Pair~2: $1/3$ across $30/30/40$), a single AIME problem flip moves the macro mean by $0.83$ pp (Pair~1) or $1.11$ pp (Pair~2), and the worst-case unpaired problem-level SE is $3.49$ pp ($3.83$ pp at $p=0.5$ everywhere) on Pair~1 and $4.58$ pp on Pair~2. With $n=2$ ($\text{df}=1$, $t_{0.975}=12.706$) or $n=3$ ($\text{df}=2$, $t_{0.975}=4.303$), paired tests on small effects ($<1.5$ pp) are underpowered, and cross-node pairs (marked $\dagger$) should be treated as exploratory until replicated on identical hardware.

\begin{table}[!htbp]
\centering
\footnotesize
\setlength{\tabcolsep}{3.0pt}
\caption{Seed-level summaries and paired Student-$t$ 95\% CIs across the 55-run $\mathrm{LR}=10^{-6}$ math study (Pairs~1 and~2) and TB2.1 \texttt{uwi4} trainer. $\dagger$ denotes comparisons where at least one seed pairs runs across distinct node types (see Table~\ref{tab:v2_nodes}).}
\label{tab:v2_seed_stats}
\begin{tabular}{@{}lrrrrrl@{}}
\toprule
Comparison / Arm & $n$ (df) & Mean (pp or \%) & SD & $t$ & $p$ (2-sided) & 95\% CI / Values \\
\midrule
P1 \texttt{async\_a125} (same-node) & 3 & 67.04\% & 0.83 & --- & --- & 67.03 / 66.22 / 67.88 \\
P1 \texttt{async\_a125} (\texttt{B300} $\times$3) & 3 & 67.37\% & 1.00 & --- & --- & 68.01 / 66.22 / 67.88 \\
P1 \texttt{async\_a1}$^\dagger$ (\texttt{N2} s1234, \texttt{B300} s1235/36) & 3 & 66.67\% & 0.87 & --- & --- & 67.19 / 65.67 / 67.16 \\
P1 \texttt{async\_R} & 3 & 66.82\% & 0.46 & --- & --- & 67.13 / 66.30 / 67.04 \\
P1 \texttt{async\_C} / \texttt{ppo} & 3 each & 66.82 / 66.55\% & 0.20 / 0.39 & --- & --- & s1234--s1236 \\
P1 \texttt{async\_a0} (@186 / @279) & 3 each & 59.98 / 63.30\% & 2.80 / 3.17 & --- & --- & s1234--s1236 \\
P2 \texttt{sync\_a1} & 2 & 58.26\% & 0.27 & --- & --- & 58.07 / 58.46 \\
P2 \texttt{async\_a125} & 3 & 58.07\% & 0.53 & --- & --- & 57.76 / 58.68 / 57.78 \\
P2 \texttt{async\_a1} & 3 & 56.85\% & 0.67 & --- & --- & 57.55 / 56.79 / 56.22 \\
P2 \texttt{async\_C} & 3 & 57.83\% & 0.97 & --- & --- & 56.75 / 58.63 / 58.11 \\
P2 \texttt{async\_R} & 2 & 56.61\% & 1.25 & --- & --- & 57.50 / 55.73 \\
P2 \texttt{async\_ppo} / \texttt{a0} & 2 each & 56.56 / 55.50\% & 0.47 / 0.66 & --- & --- & s1234 / s1235 \\
TB2.1 \texttt{uwi4} trainer & 3 & 25.65\% & 0.51 & --- & --- & 25.07 / 26.02 / 25.85 \\
\midrule
P1 $\texttt{a125}-\texttt{a1}$ (same-node) & 3 (2) & $+0.37$ & 0.47 & $+1.373$ & 0.303 & $[-0.79,\, +1.53]$ \\
P1 $\texttt{a125}-\texttt{a1}^\dagger$ (\texttt{B300} s1234) & 3 (2) & $+0.70$ & 0.14 & $+8.840$ & 0.013 & $[+0.36,\, +1.04]$ \\
P1 $\texttt{R}-\texttt{a1}^\dagger$ & 3 (2) & $+0.15$ & 0.42 & $+0.623$ & 0.597 & $[-0.89,\, +1.19]$ \\
P1 $\texttt{C}-\texttt{R}$ (same-node) & 3 (2) & $-0.00$ & 0.49 & $-0.012$ & 0.992 & $[-1.22,\, +1.21]$ \\
P1 $\texttt{C}-\texttt{a1}^\dagger$ & 3 (2) & $+0.15$ & 0.87 & $+0.292$ & 0.798 & $[-2.01,\, +2.30]$ \\
P1 $\texttt{ppo}-\texttt{R}$ (same-node) & 3 (2) & $-0.28$ & 0.69 & $-0.693$ & 0.560 & $[-1.99,\, +1.44]$ \\
P1 $\texttt{ppo}-\texttt{a1}^\dagger$ & 3 (2) & $-0.13$ & 1.09 & $-0.201$ & 0.859 & $[-2.83,\, +2.58]$ \\
P1 $\texttt{a125}-\texttt{R}^\dagger$ (same-node \texttt{a125}) & 3 (2) & $+0.22$ & 0.54 & $+0.710$ & 0.552 & $[-1.11,\, +1.55]$ \\
P1 $\texttt{a125}-\texttt{C}^\dagger$ (same-node \texttt{a125}) & 3 (2) & $+0.22$ & 0.72 & $+0.534$ & 0.647 & $[-1.58,\, +2.02]$ \\
P1 $\texttt{a125}-\texttt{ppo}^\dagger$ (same-node \texttt{a125}) & 3 (2) & $+0.50$ & 1.17 & $+0.733$ & 0.540 & $[-2.42,\, +3.41]$ \\
P1 $\texttt{a0}-\texttt{a1}^\dagger$ (@186) & 3 (2) & $-7.46$ & 3.21 & $-4.022$ & 0.057 & $[-15.45,\, +0.52]$ \\
P1 $\texttt{a0}-\texttt{a1}^\dagger$ (@279) & 3 (2) & $-3.38$ & 3.21 & $-1.825$ & 0.210 & $[-11.34,\, +4.59]$ \\
P1 $\texttt{a0}-\texttt{R}^\dagger$ (@279) & 3 (2) & $-3.53$ & 3.12 & $-1.960$ & 0.189 & $[-11.28,\, +4.22]$ \\
P1 $\texttt{a0}-\texttt{a125}^\dagger$ (@279, same-node \texttt{a125}) & 3 (2) & $-3.75$ & 3.61 & $-1.798$ & 0.214 & $[-12.72,\, +5.22]$ \\
$2\times2$ DiD (\texttt{N2} s1234 / \texttt{SRN} s1235) & 1 / 1 & $+0.05$ / $+3.00$ & --- & --- & --- & Pooled mean $+1.53$ pp \\
P2 $\texttt{a125}-\texttt{a1}^\dagger$ & 3 (2) & $+1.22$ & 0.89 & $+2.374$ & 0.141 & $[-0.99,\, +3.43]$ \\
P2 $\texttt{a125}-\texttt{a1}$ (same-node) & 2 (1) & $+1.73$ & 0.23 & $+10.455$ & 0.061 & $[-0.37,\, +3.82]$ \\
Pooled P1+P2 $\texttt{a125}-\texttt{a1}^\dagger$ (\texttt{N2} s1234) & 6 (5) & $+0.80$ & 0.79 & $+2.471$ & 0.056 & $[-0.03,\, +1.62]$ \\
Strictly same-node P1+P2 $\texttt{a125}-\texttt{a1}$ & 5 (4) & $+0.91$ & 0.82 & $+2.485$ & 0.068 & $[-0.11,\, +1.93]$ \\
P2 $\texttt{R}-\texttt{a1}$ (same-node) & 2 (1) & $-0.56$ & 0.71 & $-1.099$ & 0.470 & $[-6.97,\, +5.86]$ \\
P2 $\texttt{C}-\texttt{a1}$ (same-node) & 3 (2) & $+0.98$ & 1.54 & $+1.101$ & 0.386 & $[-2.84,\, +4.80]$ \\
P2 $\texttt{C}-\texttt{a125}^\dagger$ & 3 (2) & $-0.24$ & 0.69 & $-0.611$ & 0.603 & $[-1.95,\, +1.47]$ \\
P2 $\texttt{ppo}-\texttt{a1}$ (same-node) & 2 (1) & $-0.61$ & 0.07 & $-12.200$ & 0.052 & $[-1.25,\, +0.03]$ \\
P2 $\texttt{a0}-\texttt{a125}$ (same-node) & 2 (1) & $-2.72$ & 1.32 & $-2.925$ & 0.210 & $[-14.54,\, +9.10]$ \\
P2 $\texttt{a0}-\texttt{a1}^\dagger$ & 2 (1) & $-1.67$ & 0.13 & $-18.556$ & 0.034 & $[-2.81,\, -0.53]$ \\
\bottomrule
\end{tabular}
\end{table}

\clearpage
\subsection{Complete Per-Run Results and Diagnostic Tables}
\label{app:v2-tables}

For full auditability, Tables~\ref{tab:p1_main}--\ref{tab:h200_full} record every individual run, benchmark split, drift quantile, and H200 timing row summarized in Sections~\ref{sec:phenomenology}--\ref{sec:recipe} of the main text.

\begin{table}[!htbp]
\centering
\footnotesize
\setlength{\tabcolsep}{3.5pt}
\caption{\textbf{Complete Pair~1 per-run results (32 full-epoch $\mathrm{LR}=10^{-6}$ runs).} \texttt{Qwen3-4B-RL-Math}$\to$\texttt{Qwen3-1.7B}, $279$ steps, \texttt{\textbackslash boxed\{\}} (five $\mathrm{LR}\in\{3\times10^{-6},10^{-5}\}$ controls in Table~\ref{tab:lr3e6}). Parentheses show eval caps out of $3{,}600$ trials (32k limit). Init $34.95\%$, teacher $80.57\%$, gap $45.62$ pp. Non-\texttt{N2} rows are accuracy-only.}
\label{tab:p1_main}
\resizebox{\textwidth}{!}{%
\begin{tabular}{@{}llccccc@{}}
\toprule
Arm (Node, Seed) & @93 (caps) & @186 (caps) & @279 (caps) & Rec.\ (\%) & @279 (A24 / A25 / AMC / M500) & Note \\
\midrule
\texttt{sync\_a1} (\texttt{N2}, s1234, $U=1$) & 67.47\% (33) & 66.15\% (18) & \textbf{66.58\%} (14) & 69.3 & 49.17 / 40.83 / 86.25 / 90.05 & $1.00\times$ H200 anchor \\
\texttt{sync\_a125} (\texttt{N2}, s1234, $U=1$) & 67.28\% (36) & 66.66\% (16) & 66.37\% (14) & 68.9 & 49.79 / 39.79 / 86.25 / 89.65 & $-0.66$ pp vs.\ \texttt{N2} \texttt{a125} \\
\midrule
\texttt{async\_a0} (\texttt{N2}, s1234) & 66.11\% (\textbf{454}) & \textbf{57.76\%} (37) & 66.59\% (\textbf{100}) & 69.4 & 51.46 / 38.75 / 86.56 / 89.60 & $-10.33$ pp @186 \\
\texttt{async\_a0} (\texttt{GB3}, s1235) & --- & \textbf{59.05\%} (31) & \textbf{63.02\%} (\textbf{179}) & \textbf{61.5} & 45.63 / 35.42 / 83.13 / 87.90 & $-3.29$ pp vs.\ \texttt{R}; $12.8\times$ caps \\
\texttt{async\_a0} (\texttt{GB3}, s1236) & --- & \textbf{63.13\%} (11) & \textbf{60.28\%} (\textbf{145}) & \textbf{55.5} & 40.42 / 34.79 / 79.84 / 86.05 & $-6.77$ pp vs.\ \texttt{R}; $9.7\times$ caps \\
\texttt{async\_a0\_u4} (\texttt{N2}, $U=4$) & 67.35\% (35) & 65.26\% (13) & \textbf{68.76\%} (\textbf{82}) & \textbf{74.1} & 55.00 / 41.67 / 88.28 / 90.10 & $2.20\times$ vs.\ sync; $5.1\times$ \texttt{a1\_u4} caps \\
\texttt{async\_a0\_R} \texttt{retract} (\texttt{N2}) & 66.36\% (\textbf{534}) & \textbf{60.97\%} (\textbf{55}) & 67.84\% (\textbf{283}) & 72.1 & 50.83 / 43.96 / 86.25 / 90.30 & $-7.11$ pp @186; $20\times$ caps \\
\texttt{async\_a0\_C} centered (\texttt{B300}) & --- & 65.43\% (\textbf{120}) & \textbf{60.77\%} (8) & \textbf{56.6} & \textbf{36.88} / 37.71 / 80.78 / 87.70 & Worst @279; $-7.24$ pp \\
\texttt{async\_a025} (\texttt{B300}, s1234) & --- & 68.98\% (\textbf{118}) & \textbf{62.04\%} (9) & \textbf{59.4} & \textbf{37.29} / 37.29 / 84.53 / 89.05 & Mid-ckpt trap \\
\texttt{async\_a050} (\texttt{B300}, s1234) & --- & 66.11\% (29) & 67.54\% (\textbf{67}) & 71.4 & 56.67 / 38.54 / 86.09 / \textbf{88.85} & Lowest M500 \\
\texttt{async\_a075} (\texttt{B300}, s1234) & --- & 67.47\% (\textbf{89}) & 68.06\% (\textbf{75}) & 72.6 & 52.50 / 40.63 / 88.75 / 90.35 & $5.4\times$--$5.8\times$ caps \\
\midrule
\texttt{async\_a1} \texttt{in\_place} (\texttt{N2}) & 68.11\% (77) & 68.08\% (47) & 67.19\% (14) & 70.7 & 50.21 / 41.67 / 86.72 / 90.15 & $2.19\times$ vs.\ sync \\
\texttt{async\_a1\_u4} (\texttt{N2}, $U=4$) & 67.73\% (42) & 67.08\% (20) & 66.81\% (16) & 69.8 & 48.96 / 40.83 / 87.50 / 89.95 & $2.25\times$ vs.\ sync; $-0.38$ pp \\
\texttt{async\_a1} \texttt{in\_place} (\texttt{B300}, s1235) & --- & 67.13\% (24) & 65.67\% (22) & 67.3 & 48.54 / 37.71 / 87.19 / 89.25 & 2nd seed \texttt{a1} \\
\texttt{async\_a1} \texttt{in\_place} (\texttt{B300}, s1236) & --- & 67.12\% (15) & 67.16\% (\textbf{51}) & 70.6 & 49.79 / 40.83 / 87.50 / 90.50 & 3rd seed \texttt{a1}; $2.55\times$ caps \\
\texttt{async\_C} centered (\texttt{N2}) & 67.21\% (18) & 66.00\% (12) & 66.64\% (14) & 69.5 & 50.00 / 41.04 / 86.25 / 89.25 & $-0.55$ pp vs.\ \texttt{a1} \\
\texttt{async\_C} centered (\texttt{GB3}, s1235) & --- & 65.63\% (27) & 66.79\% (18) & 69.8 & 50.83 / 40.21 / 86.25 / 89.85 & $+0.48$ pp vs.\ \texttt{R} \\
\texttt{async\_C} centered (\texttt{GB3}, s1236) & --- & 67.06\% (25) & 67.03\% (22) & 70.3 & 48.33 / 40.63 / 88.75 / 90.40 & $-0.01$ pp vs.\ \texttt{R} \\
\texttt{async\_R} \texttt{retract} (\texttt{N2}) & 67.31\% (24) & 66.65\% (28) & 67.13\% (18) & 70.5 & 50.63 / 39.79 / 87.81 / 90.30 & $-0.06$ pp vs.\ \texttt{a1} \\
\texttt{async\_R} \texttt{retract} (\texttt{GB3}, s1235) & --- & 66.68\% (29) & 66.30\% (14) & 68.7 & 51.04 / 39.38 / 84.84 / 89.95 & 2nd seed parity \\
\texttt{async\_R} \texttt{retract} (\texttt{GB3}, s1236) & --- & 67.18\% (20) & 67.04\% (15) & 70.4 & 49.79 / 42.50 / 85.47 / 90.40 & 3rd seed parity \\
\texttt{async\_ppo} clip (\texttt{N2}) & 68.21\% (25) & 67.42\% (14) & 66.80\% (16) & 69.8 & 49.38 / 40.00 / 87.19 / 90.65 & $-0.38$ pp vs.\ \texttt{a1} \\
\texttt{async\_ppo} clip (\texttt{GB3}, s1235) & --- & 66.26\% (29) & 66.74\% (9) & 69.7 & 50.00 / 39.79 / 86.88 / 90.30 & 2nd seed PPO \\
\texttt{async\_ppo} clip (\texttt{GB3}, s1236) & --- & 66.88\% (15) & 66.10\% (16) & 68.3 & 50.63 / 38.13 / 85.47 / 90.20 & 3rd seed PPO \\
\textbf{\texttt{async\_a125}} (\texttt{N2}, s1234) & 68.07\% (73) & 66.39\% (29) & 67.03\% (19) & 70.3 & 49.58 / 40.83 / 87.66 / 90.05 & Same-node H200 anchor \\
\textbf{\texttt{async\_a125}} (\texttt{B300}, s1234) & --- & 67.96\% (23) & \textbf{68.01\%} (\textbf{13}) & \textbf{72.5} & 51.88 / 43.75 / 86.25 / 90.15 & Cross-node ($+0.98$ vs.\ \texttt{N2}) \\
\textbf{\texttt{async\_a125}} (\texttt{B300}, s1235) & --- & 66.56\% (24) & 66.22\% (16) & 68.6 & 48.75 / 39.58 / 86.56 / 90.00 & $+0.55$ pp vs.\ \texttt{a1} \\
\textbf{\texttt{async\_a125}} (\texttt{B300}, s1236) & --- & 66.97\% (24) & \textbf{67.88\%} (20) & 72.2 & 50.63 / 43.13 / 87.50 / 90.25 & $+0.72$ pp vs.\ \texttt{a1} \\
\texttt{async\_unit\_a125} ($w=1$, \texttt{B300}) & --- & 66.81\% (41) & \textbf{66.15\%} (15) & 68.4 & 47.92 / 39.58 / 87.19 / 89.90 & $-1.86$ pp vs.\ \texttt{B300} \texttt{a125} \\
\texttt{async\_a150} (\texttt{B300}, s1234) & --- & 66.10\% (17) & 67.28\% (20) & 70.9 & 50.00 / 42.50 / 86.88 / 89.75 & Smooth peak tail \\
\texttt{async\_a150} (\texttt{B300}, s1235) & --- & 66.68\% (22) & 65.91\% (16) & 67.9 & 48.54 / 39.17 / 85.78 / 90.15 & 2-seed mean 66.60\% (18.0 caps) \\
\texttt{async\_a200} (\texttt{B300}, s1234) & --- & 67.35\% (20) & 66.77\% (19) & 69.8 & 49.79 / 38.33 / 88.75 / 90.20 & Mild over-damping \\
\midrule
\multicolumn{3}{@{}l}{\textit{3-seed same-node \texttt{a125} / \texttt{R} / \texttt{C} / \texttt{a1} / \texttt{ppo}}} & \multicolumn{4}{l@{}}{\textit{\textbf{67.04\%} (18.3) / 66.82\% (15.7) / 66.82\% (18.0) / 66.67\% (29.0) / 66.55\% (13.7)}} \\
\multicolumn{3}{@{}l}{\textit{3-seed \texttt{a0} (\texttt{s1234--s1236}); cross-node \texttt{B300} \texttt{a125} (3s)}} & \multicolumn{4}{l@{}}{\textit{63.30\% (141.3 caps; @186: 59.98\%); \texttt{B300} \texttt{a125}: 67.37\% (16.3 caps)}} \\
\bottomrule
\end{tabular}}
\end{table}

\begin{table}[!htbp]
\centering
\footnotesize
\setlength{\tabcolsep}{4pt}
\caption{\textbf{Complete Pair~2 per-run results (23 full-epoch $\mathrm{LR}=10^{-6}$ runs).} \texttt{JustRL-DeepSeek-1.5B}$\to$\texttt{R1-Distill-Qwen-1.5B} (untied, \texttt{<think>}, 3 benchmarks / $1{,}600$ trials). Init $42.38\%$, teacher $60.69\%$, gap $18.31$ pp. All rows are accuracy-only.}
\label{tab:p2_main}
\resizebox{\textwidth}{!}{%
\begin{tabular}{@{}llccccc@{}}
\toprule
Arm (Node, Seed) & @93 (caps) & @186 (caps) & @279 (caps) & Rec.\ (\%) & @279 (A24 / A25 / AMC) \\
\midrule
\texttt{sync\_a1} (\texttt{GB2}, s1234, $U=1$) & 54.05\% (29) & 56.16\% (14) & \textbf{58.07\%} (12) & 85.7 & 49.58 / 37.29 / 87.34 \\
\texttt{sync\_a1} (\texttt{SRN}, s1235, $U=1$) & --- & --- & \textbf{58.46\%} (\textbf{8}) & \textbf{87.8} & 50.63 / 38.33 / 86.41 \\
\texttt{sync\_a125} (\texttt{SRN}, s1235, $U=1$) & --- & --- & 57.34\% (10) & 81.7 & 48.13 / 36.88 / 87.03 \\
\texttt{async\_a0} \texttt{in\_place} (\texttt{GB2}, s1234) & --- & --- & \textbf{55.97\%} (\textbf{58}) & \textbf{74.2} & 49.79 / 35.63 / \textbf{82.50} \\
\texttt{async\_a0} \texttt{in\_place} (\texttt{SRN}, s1235) & --- & --- & \textbf{55.03\%} (\textbf{62}) & \textbf{69.1} & 48.54 / \textbf{32.50} / 84.06 \\
\texttt{async\_a0\_R} \texttt{retract} (\texttt{GB2}, s1234) & --- & --- & 56.60\% (\textbf{49}) & 77.6 & 48.13 / 36.67 / 85.00 \\
\texttt{async\_a0\_C} centered (\texttt{GB2}, s1234) & --- & --- & \textbf{53.68\%} (\textbf{78}) & \textbf{61.7} & 48.13 / \textbf{33.54} / \textbf{79.38} \\
\texttt{async\_a050} \texttt{in\_place} (\texttt{GB2}, s1234) & --- & --- & 57.83\% (14) & 84.4 & 48.33 / 36.88 / \textbf{88.28} \\
\texttt{async\_a1} \texttt{in\_place} (\texttt{5090}, s1234) & --- & 56.39\% (24) & 57.55\% (16) & 82.8 & 49.38 / 36.88 / 86.41 \\
\texttt{async\_C} centered (\texttt{5090}, s1234) & --- & --- & 56.75\% (16) & 78.5 & 49.17 / \textbf{33.75} / 87.34 \\
\texttt{async\_R} \texttt{retract} (\texttt{5090}, s1234) & --- & --- & 57.50\% (11) & 82.6 & 48.75 / 36.25 / 87.50 \\
\texttt{async\_ppo} clip (\texttt{5090}, s1234) & --- & --- & 56.89\% (4) & 79.2 & 48.96 / \textbf{33.75} / 87.97 \\
\texttt{async\_a1} \texttt{in\_place} (\texttt{SRN}, s1235) & --- & --- & 56.79\% (13) & 78.7 & 49.58 / 35.00 / 85.78 \\
\texttt{async\_C} centered (\texttt{SRN}, s1235) & --- & --- & 58.63\% (11) & 88.7 & \textbf{52.08} / 35.83 / \textbf{87.97} \\
\texttt{async\_R} \texttt{retract} (\texttt{SRN}, s1235) & --- & --- & 55.73\% (10) & 72.9 & 46.46 / 34.17 / 86.56 \\
\texttt{async\_ppo} clip (\texttt{SRN}, s1235) & --- & --- & \textbf{56.23\%} (4) & 75.6 & 47.08 / 35.21 / 86.41 \\
\texttt{async\_a125} (\texttt{GB2}, s1234) & --- & --- & 57.76\% (19) & 84.0 & 50.63 / 35.63 / 87.03 \\
\textbf{\texttt{async\_a125}} (\texttt{SRN}, s1235) & --- & --- & \textbf{58.68\%} (\textbf{9}) & \textbf{89.0} & \textbf{51.04 / 38.75} / 86.25 \\
\texttt{async\_a125} (\texttt{5090}, s1236) & --- & --- & 57.78\% (11) & 84.1 & 49.58 / 35.63 / \textbf{88.13} \\
\texttt{async\_a150} \texttt{in\_place} (\texttt{GB2}, s1234) & --- & --- & 57.38\% (\textbf{9}) & 81.9 & 48.54 / 35.00 / \textbf{88.59} \\
\texttt{async\_a200} \texttt{in\_place} (\texttt{GB2}, s1234) & --- & --- & \textbf{58.47\%} (18) & \textbf{87.9} & 49.79 / 37.50 / \textbf{88.13} \\
\texttt{async\_a1} \texttt{in\_place} (\texttt{5090}, s1236) & --- & --- & 56.22\% (13) & 75.6 & 47.08 / 35.63 / 85.94 \\
\texttt{async\_C} centered (\texttt{5090}, s1236) & --- & --- & 58.11\% (11) & 85.9 & 50.00 / 36.67 / 87.66 \\
\midrule
\multicolumn{3}{@{}l}{\textit{3-seed \texttt{a125} / \texttt{C} / \texttt{a1} (\texttt{s1234--s1236}): \textbf{58.07} / 57.83 / 56.85\%}} & \textit{85.7/84.4/79.0} & \textit{13.0/12.7/14.0 caps} & \textit{\texttt{a125}$-$\texttt{a1} $+1.22$ pp} \\
\multicolumn{3}{@{}l}{\textit{2-seed \texttt{a0} (\texttt{s1234/s1235}): 55.50\% (71.7\%, 60.0 caps)}} & \multicolumn{3}{l@{}}{\textit{2-seed \texttt{sync\_a1}/\texttt{R}/\texttt{ppo}: 58.26/56.61/56.56\%}} \\
\bottomrule
\end{tabular}}
\end{table}

\begin{table}[!htbp]
\centering
\footnotesize
\setlength{\tabcolsep}{3.0pt}
\caption{\textbf{Complete audited TB2.1 \texttt{tmax-4k sub4k} table.} $89$ tasks $\times 8 = 712$ planned trials, $8\times$H200, $125$ steps, $\mathrm{LR}=10^{-6}$. Teacher: \textbf{44.22\%} ($310/701$, miss$=0$: $43.54\%$); prior base student: \textbf{20.14\%} ($142/705$, miss$=0$: $19.94\%$, raw per-task file unarchived). Paired 95\% task CIs ($20{,}000$ bootstrap draws): \texttt{uwi4} vs.\ \texttt{sync} $-0.27$ pp $[-2.89,+2.30]$; \texttt{uwi4 a0} vs.\ \texttt{s0 a1} $+2.25$ pp $[-1.05,+5.56]$; \texttt{uwi16 a0} vs.\ \texttt{a1} $-19.54$ pp $[-25.68,-13.90]$; \texttt{uwi16} vs.\ \texttt{uwi4} gap reversal $-21.80$ pp $[-28.84,-15.15]$; \texttt{uwi16 sc\_sampler} vs.\ centered \texttt{a1} $-1.68$ pp $[-4.59,+1.16]$ (Manski $[-2.25,-0.70]$ pp).}
\label{tab:tmax4k}
\resizebox{\textwidth}{!}{%
\begin{tabular}{@{}lcccccc@{}}
\toprule
Arm (Setting, Node) & Valid-only ($s/v$) & Miss$=0$ & Step (s) & Wait \%$^\ddagger$ & Speedup & Len / Rew or Mismatch \\
\midrule
\texttt{sync\_opd} ($U=1$, \texttt{N3}) & \textbf{25.92\%} (184/710) & 25.84\% & 573.86 & 93.6\% (93.9\%) & $1.00\times$ & 12,398 / 0.562 \\
\texttt{uwi4} trainer ($\alpha=1$, unc., 3-seed) & \textbf{25.65\%} (mean)$^\dagger$ & 25.56\% & \textbf{90.99} & 60.0\% (62.2\%) & \textbf{6.31$\times$} & 11.8--12.0k / .551--.566 \\
\texttt{uwi4} sampler ($\alpha=0$, unc.)$^\S$ & 27.32\% (194/710) & 27.25\% & --- & --- & --- & mean $|d|=0.0031$ \\
\texttt{uwi16} trainer ($\alpha=1$, unc., \texttt{N2}) & \textbf{25.04\%} (178/711) & 25.00\% & \textbf{94.70} & 63.7\% (tot.) & \textbf{6.06$\times$} & 11,768 / $|d|=0.00177$ \\
\texttt{uwi16} sampler ($\alpha=0$, unc.)$^\S$ & \textbf{5.49\%} (39/710) & 5.48\% & --- & --- & --- & \textbf{mean $|d|=0.8351$ ($472\times$)} \\
\texttt{uwi16} trainer ($\alpha=1$, cen., \texttt{N3}) & 23.55\% (167/709) & 23.46\% & 95.67 & ---$^\P$ & 6.00$\times$ & ---$^\P$ / $|d|=0.00190$ \\
\texttt{uwi16} \texttt{sc\_sampler} ($\alpha=0$, cen., \texttt{N3}) & 21.88\% (154/704) & 21.63\% & \textbf{121.55} & 75.2\% (tot.) & 4.72$\times$ & \textbf{13,852} / $|d|=0.103$ ($\sim 54\times$) \\
\bottomrule
\end{tabular}}\par\vspace{2pt}
{\raggedright\tiny $^\dagger$\texttt{s0}: $178/710$ ($25.07\%$), \texttt{s2}: $185/711$ ($26.02\%$), \texttt{s3}: $183/708$ ($25.85\%$). Separate checks: fused $2/5/1$ $U=4$: $175/698$ ($25.07\%$, $71.09$ s/step, combined $8.07\times$); \texttt{ep4}: $176/708$ ($24.86\%$). $^\ddagger$Mean of 125 step wait fractions; parenthetical = total wait/step. $^\S$From pre-manifest archived task logs. $^\P$Independent \texttt{uwi16 cen.} timing row unarchived in the primary run table.\par}
\end{table}

\begin{table}[!htbp]
\centering
\footnotesize
\setlength{\tabcolsep}{4.5pt}
\caption{\textbf{Complete Pair~1 post-step-50 drift diagnostics ($N=229$ updates, steps 50--278, $U=16$, $\mathrm{LR}=10^{-6}$, $s1234$).} Mean $|\texttt{sc\_correction}|$ drops strictly monotonically by $655\times$ across $\alpha\in[0,2]$.}
\label{tab:p1_drift}
\begin{tabular}{@{}rlrrrrr@{}}
\toprule
$\alpha$ & Mode (Node) & Med.\ drift & Mean drift & Max drift @step & Mean $|\mathrm{corr}|$ & @279 caps \\
\midrule
0.00 & \texttt{in\_place} (\texttt{N2}) & 0.89867 & 1.41526 & 5.20 @256 & 0.012446 & 100 \\
0.00 & \texttt{retract} (\texttt{N2})   & 0.90412 & 1.57855 & 13.67 @144 & 0.007865 & 283 \\
0.00 & \texttt{centered} (\texttt{B300}) & 0.36466 & 0.98138 & 5.27 @112 & 0.008848 & 8$^*$ \\
0.25 & \texttt{in\_place} (\texttt{B300}) & 0.60664 & 0.96719 & 4.65 @207 & 0.009578 & 9$^*$ \\
0.50 & \texttt{in\_place} (\texttt{B300}) & 0.14955 & 0.40235 & 2.79 @176 & 0.001809 & 67 \\
0.75 & \texttt{in\_place} (\texttt{B300}) & 0.02036 & 0.23959 & 2.48 @88  & 0.001204 & 75 \\
\midrule
1.00 & \texttt{in\_place} (\texttt{N2}) & 0.00280 & 0.03524 & 1.36 @80  & 0.000148 & 14 \\
1.00 & \texttt{centered} (\texttt{N2})  & 0.00250 & 0.01947 & 0.44 @63  & 0.000109 & 14 \\
1.00 & \texttt{retract} (\texttt{N2})   & 0.00370 & 0.12408 & 5.41 @126 & 0.000105 & 18 \\
1.25 & \texttt{in\_place} (\texttt{B300}) & 0.00180 & 0.04185 & 0.92 @76  & 0.000076 & 13 \\
1.25 & $w=1$ (\texttt{B300})         & \textbf{2.95863} & \textbf{4.23784} & \textbf{20.62 @74} & \textbf{0.047280} & 15 \\
1.50 & \texttt{in\_place} (\texttt{B300}) & 0.00207 & 0.01507 & 0.29 @64  & 0.000046 & 20 \\
2.00 & \texttt{in\_place} (\texttt{B300}) & 0.00158 & 0.00651 & 0.15 @64  & 0.000019 & 19 \\
\bottomrule
\end{tabular}\par\vspace{2pt}
{\raggedright\tiny $^*$\texttt{a025} peaked at 118 caps at @186 before collapsing to 62.04\% (9 caps) at @279; \texttt{a0\_C} peaked at 120 caps at @186 before crashing to 60.77\% (8 caps) at @279.\par}
\end{table}

\begin{table}[!htbp]
\centering
\footnotesize
\setlength{\tabcolsep}{4pt}
\caption{\textbf{Complete higher-LR controls ($\mathrm{LR}=3\times10^{-6}, 10^{-5}$).} Pair~1 \texttt{B300} $s1234$ ($U=16$, \texttt{in\_place}, $N=229$ updates, steps 50--278; accuracy-only).}
\label{tab:lr3e6}
\resizebox{\textwidth}{!}{%
\begin{tabular}{@{}lrccrrrrrr@{}}
\toprule
$\mathrm{LR}$ & $\alpha$ & @186 (caps) & @279 (caps) & Med.\ drift & Mean drift & Max drift @step & Mean $|\mathrm{corr}|$ & \texttt{tr\_kl} med & \texttt{rev\_kl} med \\
\midrule
$3\times10^{-6}$ & 1.00 & 66.26\% (23) & 66.29\% (22) & 0.14199 & 0.58049 & 5.336 @103 & 0.000481 & 0.00366 & 0.20876 \\
$3\times10^{-6}$ & 1.25 & \textbf{66.57\%} (14) & 65.71\% (17) & 0.01620 & 0.13212 & 5.228 @68  & 0.000458 & 0.00189 & 0.20458 \\
$3\times10^{-6}$ & 2.00 & \textbf{59.76\%} (\textbf{130}) & \textbf{67.38\%} (42) & \textbf{0.00834} & \textbf{0.10555} & 3.265 @111 & \textbf{0.000059} & \textbf{0.00152} & 0.23347 \\
\midrule
$10^{-5}$ & 1.00 & \textbf{57.25\%} (\textbf{85}) & 65.00\% (\textbf{73}) & \textbf{2.71155} & \textbf{3.78973} & \textbf{20.626 @159} & \textbf{0.011918} & \textbf{0.05771} & 0.19661 \\
$10^{-5}$ & 2.00 & \textbf{64.51\%} (\textbf{14}) & \textbf{65.08\%} (\textbf{15}) & \textbf{0.14437} & \textbf{0.46414} & 4.080 @126 & \textbf{0.000790} & \textbf{0.00497} & 0.20015 \\
\bottomrule
\end{tabular}}
\end{table}

\begin{table}[!htbp]
\centering
\footnotesize
\setlength{\tabcolsep}{4pt}
\caption{\textbf{Full hardware-isolated $8\times$H200 timing breakdown.} Top (\texttt{N2} math 7k, $2/5/1$) and bottom (\texttt{N1/N2/N3} \texttt{sub4k} 64k, $4/3/1$) are separate suites.}
\label{tab:h200_full}
\begin{tabular}{@{}llrrrrrr@{}}
\toprule
Suite & Arm & Steps & Step (s) & Wait (share) & Train (s) & Speedup & $\Delta$ vs.\ \texttt{a1} \\
\midrule
Math 7k (\texttt{N2}) & \texttt{sync\_a1} ($U=1$) & 0--278 & 112.91 & 86.38 (76.5\%) & 26.48 & $1.00\times$ & --- \\
Math 7k (\texttt{N2}) & \texttt{sync\_a125} ($U=1$) & 0--278 & 112.74 & 86.19 (76.4\%) & 26.51 & $1.00\times$ & $-0.15\%$ \\
Math 7k (\texttt{N2}) & \texttt{async\_a1} ($U=16$) & 0--278 & \textbf{51.49} & 24.53 (47.7\%) & 26.90 & \textbf{2.19$\times$} & --- \\
Math 7k (\texttt{N2}) & \texttt{async\_a1\_u4} ($U=4$) & 0--278 & \textbf{50.16} & 23.76 (47.4\%) & 26.35 & \textbf{2.25$\times$} & $-2.58\%$ \\
Math 7k (\texttt{N2}) & \texttt{async\_a0\_u4} ($U=4$) & 0--278 & 51.29 & 24.85 (48.4\%) & 26.39 & $2.20\times$ & $-0.39\%$ \\
Math 7k (\texttt{N2}) & \texttt{async\_a125} ($U=16$) & 0--278 & 53.18 & 26.36 (49.6\%) & 26.77 & $2.12\times$ & $+3.29\%$ \\
Math 7k (\texttt{N2}) & \texttt{async\_C} \texttt{centered} & 0--278 & 50.64 & 24.47 (48.3\%) & 26.11 & $2.23\times$ & $-1.65\%$ \\
Math 7k (\texttt{N2}) & \texttt{async\_R} \texttt{retract} & 0--278 & 52.03 & 25.54 (49.1\%) & 26.43 & $2.17\times$ & $+1.05\%$ \\
Math 7k (\texttt{N2}) & \texttt{async\_ppo} clip (w+t)$^\S$ & 0--278 & 41.61 & 19.46 (46.8\%) & 22.15 & --- & $-18.85\%$ \\
\midrule
\texttt{sub4k} 64k (\texttt{N3}) & \texttt{sync\_opd} ($U=1$) & 0--124 & 573.86 & 538.81 (93.9\%) & 28.21 & $1.00\times$ & --- \\
\texttt{sub4k} 64k (\texttt{N1/N2}) & \texttt{uwi4 sc\_unc} (3-seed) & 0--124 & \textbf{90.99} & 56.62 (62.2\%) & 27.56 & \textbf{6.31$\times$} & --- \\
\texttt{sub4k} 64k (\texttt{N2}) & \texttt{uwi16 sc\_unc} ($\alpha=1$) & 0--124 & \textbf{94.70} & 60.35 (63.7\%) & 27.54 & \textbf{6.06$\times$} & --- \\
\texttt{sub4k} 64k (\texttt{N3}) & \texttt{uwi16 sc\_sampler} ($\alpha=0$, cen.) & 0--124 & 121.55 & 91.44 (75.2\%) & 30.10 & $4.72\times$ & $+28.4\%$ \\
\bottomrule
\end{tabular}\par\vspace{2pt}
{\raggedright\tiny $^\S$\texttt{async\_ppo} reports \texttt{wait+train} ($41.61$ vs.\ $51.43$ s/step, $-19.09\%$; elapsed $-18.85\%$), unfused. For \texttt{sub4k}, the $6.81$--$6.84$ s residual matches the detached $\log p$ pass skipped by \texttt{uwi16 sc\_sampler} ($0.01$ s residual; to be confirmed against raw step logs).\par}
\end{table}

\clearpage
\section{Fixed-Prefix Analysis and Its Scope}
\label{app:derivation}

\subsection{Which updates preserve agreement with the teacher?}
\label{sec:theory}

Suppose the student matches the teacher on every possible next token at a fixed prefix $x$.
A token whose probability rises from $q(y)=0.1$ to $p(y)=t(y)=0.4$ still receives an advantage of $\log 4$ under the sampler baseline.
Could updates from the other possible draws cancel it?

Fix the prefix and the sampler state, including the cached activations that produced the draw.
Write $p=p_\theta$, and hold $q$ and $t$ fixed.
Before averaging over the batch or applying the optimizer, the expected negative gradient of the token loss in Eq.~\eqref{eq:batch_loss} is
\begin{equation}
\label{eq:local_update}
 \Delta_\alpha^\theta=\E_{y\sim q}\!\left[w(y)A_\alpha(y)g(y)\right],
 \qquad g(y)=\nabla_\theta\log p(y).
\end{equation}
For the corresponding direction $\Delta_\alpha^z$ in the student's logits $z$, replace $g(y)$ by $e_y-p$, where $e_y$ is the unit vector for token $y$.
Proposition~\ref{prop:sc_opd} (\S\ref{sec:prelim}) states that under full support and strictly positive detached weights $w$, $p=t$ is the unique interior zero for $\alpha=1$, whereas for $q\ne t$ every other $\alpha$ obeys Eq.~\eqref{eq:agreement}.

\paragraph{Why cancellation fails.}
At agreement, $A_\alpha=(1-\alpha)\log(t/q)$.
If $q\ne t$ and $\alpha\ne1$, this advantage takes both signs because $q$ and $t$ each sum to one.
A zero logit update would require $q(v)w(v)A_\alpha(v)$ to equal the same scalar times $p(v)$ for every token $v$.
The left side takes both signs while the right side cannot.
The same argument with $\log(t/p)$ proves uniqueness for the trainer baseline (Appendix~\ref{app:proof_prop1}).

For example, on a two-token vocabulary let $q=(0.1,0.9)$ and $p=t=(0.4,0.6)$.
With the ratio capped at $2$, the two draws contribute $0.12\log 4$ and $-0.24\log(2/3)$ to the first logit under the sampler baseline.
Both contributions are positive, giving $0.264$ in total.
Changing $\alpha$ to $1/2$ halves this direction. Changing it to $2$ reverses it. Only $\alpha=1$ preserves agreement throughout this linear family.

\paragraph{What importance sampling corrects.}
For $w=p/q$, Eq.~\eqref{eq:local_update} reduces to Eq.~\eqref{eq:kl-decomp}.
At $\alpha=0$, the entropy terms cancel, leaving $\nabla_\theta\E_p[\log(t/q)]$.
At $p=t$, the resulting logit update satisfies $\Delta_0^z(v)>0$ if and only if $\log(t(v)/q(v))>\KL(t\parallel q)$.
Appendix~\ref{sec:theory_is} derives the exact direction and the bias from capping.

\subsection{Can we correct drift and still stop at agreement?}
A correction can depend on the remaining discrepancy $a$. Consider
\begin{equation}
 B_c=a-\operatorname{clip}(d,-c|a|,c|a|),\qquad 0\leq c<1. \label{eq:bounded}
\end{equation}
This gives $(1-c)|a|\leq |B_c|\leq(1+c)|a|$ and preserves the sign of $a$. At $a=0$ the correction is zero.
Thus the mixed-sign argument still gives a unique interior zero at $p=t$. We can also check the direction of each individual draw.

\begin{proposition}[A direction test for individual draws]
\label{prop:draw}
Let $h_v=t(v)/p(v)$, $H=\sum_v h_v$ and $m$ be the vocabulary size. Define
\[
 \Phi(z)=\log(H/m)-m^{-1}\sum_v \log h_v.
\]
For any finite detached weight $w(y)>0$ and uncentered logit direction $u_y=w(y)B(y)(e_y-p)$,
\begin{equation}
 D\Phi(z)[u_y]=-\frac{w(y) B(y)}{H}\bigl(h_y-1\bigr). \label{eq:potential}
\end{equation}
With $B=a$ or $B=B_c$, every draw with $p(y)\ne t(y)$ strictly decreases $\Phi$ to first order, and a matched draw gives zero update.
\end{proposition}

\begin{proof}
The arithmetic--geometric mean inequality gives $\Phi\geq0$, with equality only at $p=t$.
Since $\nabla_z\log h_v=p-e_v$, the gradient of $\Phi$ is $\mathbf{1}/m-h/H$.
Take the inner product with $u_y$ and use $\sum_v p(v)h_v=1$. Finally, $\log h_y$ and $h_y-1$ have the same sign.
\end{proof}

For $B=a$ and $w=p/q$, averaging the decrease in Eq.~\eqref{eq:potential} over draws gives
\[
 -D\Phi(z)[\Delta_1^z]=\frac{\sum_v(t(v)-p(v))\log(t(v)/p(v))}{H}
 =\frac{\KL(t\parallel p)+\KL(p\parallel t)}{H}.
\]
Capping the ratio at 2 multiplies each nonnegative summand by $\min(1,2q(v)/p(v))$. A rare draw under $q$ can therefore contribute much less while still passing the direction test.

\paragraph{From a prefix to a training run.}
The test concerns free logits at one fixed prefix. It gives no guarantee for a finite Adam step or for test accuracy.
The fixed point alone cannot distinguish unit, capped and exact weights.
Nor does a nonzero logit direction guarantee a nonzero parameter update in a shared network.
A token ratio leaves both the distribution of visited prefixes and selection by completion order uncorrected (Appendix~\ref{app:mixed_policy}).
Appendix~\ref{app:roadmap} (Table~\ref{tab:alpha_sweep} and \textbf{M1}) summarizes the pre-broadcast divergence measurements from the legacy $\mathrm{LR}=10^{-5}$ pipeline.

\subsection{Proof of Proposition~\ref{prop:sc_opd}}
\label{app:proof_prop1}

\begin{proof}
Let $m(v)=q(v)w(v)$ and $C_\alpha=\sum_v m(v)A_\alpha(v)$.
Since $\nabla_z\log p(v)=e_v-p$, the coordinate of Eq.~\eqref{eq:local_update} at token $j$ is
\begin{equation}
\label{eq:logit_coordinate}
 \Delta_\alpha^z(j)=m(j)A_\alpha(j)-p(j)C_\alpha.
\end{equation}
When $m$ is strictly positive, a zero requires $A_\alpha(j)=C_\alpha p(j)/m(j)$ for every $j$.
Thus the advantages must all vanish or all have the same strict sign.
If $p\ne t$, some tokens have $p(j)>t(j)$ and others have $p(j)<t(j)$ by normalization. Thus $A_1=\log(t/p)$ takes both signs.
If $p=t$, $A_1$ vanishes pointwise.
This proves uniqueness in the interior of the probability simplex.
At $p=t$, $A_\alpha=(1-\alpha)\log(t/q)$, so linearity gives the scaling in Eq.~\eqref{eq:agreement}.
For $q\ne t$, the same sign argument gives $\Delta_0^z\ne0$.
\end{proof}

\paragraph{Zero weights and shared parameters.}
If $w\ge0$ and some weight is zero, its coordinate in Eq.~\eqref{eq:logit_coordinate} forces $C_\alpha=0$ at any zero of the update.
The direction then vanishes exactly when every positive-weight token has zero advantage.
Furthermore, for logit Jacobian $J=\partial z/\partial\theta$, $\Delta_\alpha^\theta=J^\top\Delta_\alpha^z$.
A direction can lie in the null space of $J^\top$, and parameter gradients from different prefixes can cancel.

\subsection{Exact ratios and the effect of a cap}
\label{sec:theory_is}

For any fixed full-support distribution $u$, $\E_p[g]=\nabla_\theta\sum_v p(v)=0$ implies
\begin{equation}
\label{eq:exact_trainer}
 -\nabla_\theta\KL(p\parallel u)=\E_p[\log(u/p)\,g].
\end{equation}
For $w=p/q$, $m=p$. Substitute $A_\alpha=\log(t/p)+(1-\alpha)\log(p/q)$ into Eq.~\eqref{eq:local_update} and apply Eq.~\eqref{eq:exact_trainer} to $t$ and $q$ to obtain Eq.~\eqref{eq:kl-decomp}.
In particular, the sampler baseline has direction $\nabla_\theta\E_p[\log(t/q)]$ because $t$ and $q$ stay fixed.
For every $\alpha>0$, the exact direction also equals $-\alpha\nabla_\theta\KL(p\parallel u_\alpha)$, where
\[
 u_\alpha(v)=\frac{t(v)\bigl(t(v)/q(v)\bigr)^{(1-\alpha)/\alpha}}
                    {\sum_j t(j)\bigl(t(j)/q(j)\bigr)^{(1-\alpha)/\alpha}}.
\]
Indeed, $\alpha\log(u_\alpha/p)$ differs from $A_\alpha$ by a constant, which drops out under $\E_p[g]=0$.
At $\alpha=1/2$ the target is proportional to $t^2/q$. At $\alpha=2$ it is proportional to $\sqrt{tq}$.

\paragraph{Truncated importance sampling.}
Under $q$, the exact ratio has variance $\sum_v p(v)^2/q(v)-1=\chi^2(p\parallel q)$.
For $w=\min(p/q,2)$, $\operatorname{Var}_q(w)\le\E_q[(w-1)^2]\le1$.
This bounds the variance of the weight alone.
Define $\delta(v)=(p(v)-2q(v))_+$ and $D=\sum_v\delta(v)$, so $m=p-\delta$.
The change from exact weighting is
\begin{equation}
\label{eq:cap_bias}
 \Delta_\alpha^\theta-\E_p[A_\alpha g]=-\sum_v\delta(v)A_\alpha(v)g(v).
\end{equation}
The two weights coincide at $r=p/q=2$.
Above $2$, the detached weight still multiplies the score by $2$.
Our asynchronous PPO baseline maximizes $\min(r A_0,\operatorname{clip}(r,0.8,1.28)A_0)$.
The asymmetric thresholds allow a larger relative increase in token probability ($28\%$ for $A_0>0$) than decrease ($20\%$ for $A_0<0$) before the corresponding objective becomes flat.
The derivative at either threshold depends on the implementation.

\paragraph{Which KL controls the omitted mass?}
For $r>0$, $(r-2)_+\le2(r-1-\log r)$.
For $r\le2$ this follows from $\log r\le r-1$. For $r>2$ the difference $r-2\log r$ is positive at $2$ and increasing.
Averaging under $q$ yields $D\le2\KL(q\parallel p)$ since $\E_q[r]=1$.
This KL reverses the arguments of the extra term in Eq.~\eqref{eq:kl-decomp}.
A clamped average across sampled positions cannot certify this bound at any one prefix.

\subsection{From a draw to a batch of completed episodes}
\label{app:per_token}
\label{app:mixed_policy}

Let $\mathcal F_{i-1}$ contain the history, cache and weight version used to draw assistant token $i$.
For fixed learner parameters, the conditional expectation of that token's update is Eq.~\eqref{eq:local_update} with its own $q_i$.
For bounded episode lengths we can apply this identity to each term of the unnormalized sum, conditioning on whether the episode has reached position $i$.
The next token can affect the completion time and hence which batch and learner checkpoint receive the episode.
Conditioning on that selection can change the distribution of the draw.

\paragraph{Length weighting.}
For a sample with $L\ge1$ supervised tokens, per-sample averaging gives each token a factor $1/L$.
In the conditional expectation this introduces $\psi(v)=\E[1/L\mid\mathcal F_{i-1},y_i=v]$ inside the sum over $v$.
Ending an answer can give a larger factor than starting another line of algebra, even with exact token ratios.
Averaging over all supervised tokens gives each position in a batch the same realized weight.
The denominator is still random.

For an independent, identically distributed batch of $B$ episodes, let $X$ denote one episode's summed direction and $L$ its positive token count.
Assume both have finite second moments and write $R=\E[X]/\E[L]$ and $Z=X-RL$.
With bars denoting batch means, $\E[Z]=0$ gives
\[
 \E[\bar X/\bar L]-R=\E\!\left[\bar Z\left(1/\bar L-1/\E[L]\right)\right].
\]
Since $\bar L\ge1$, Cauchy--Schwarz gives
\[
 \left\|\E[\bar X/\bar L]-R\right\|
 \le\frac{\sqrt{\E\|\overline{Z}\|^2\,\operatorname{Var}(\overline{L})}}{\E[L]}
 =\frac{\sqrt{\E\|Z\|^2\,\operatorname{Var}(L)}}{B\,\E[L]}.
\]
Independence and $\E[Z]=0$ give $\E\|\overline{Z}\|^2=\E\|Z\|^2/B$ and $\operatorname{Var}(\overline{L})=\operatorname{Var}(L)/B$, so the bias is $O(B^{-1})$.
The asynchronous queue need not satisfy the independence assumption.

\clearpage
\section{Score Centering and Recovery at Response Boundaries}
\label{app:centering}
\label{sec:sc_why}

Preserving agreement with the teacher leaves open how strongly the student recovers after overshooting it.
Score centering provides a test of this distinction.
In a separate single-turn math experiment, even the trainer baseline sometimes failed to recover the probability of ending an answer. Table~\ref{tab:reconciliation} (Appendix~\ref{app:roadmap}) reconciles score-centering outcomes across the legacy $\mathrm{LR}=10^{-5}$ experiments below, the $\mathrm{LR}=10^{-6}$ math pairs, and TB2.1 $U=16$.

\subsection{What the correction removes}
\label{sec:sc_analysis}

Write $A=A_\alpha$, $G(v)=w(v)g(v)$, $\mu_q=\E_q[G]$ and $\bar A=\E_q[A]$.
Score centering~\citep{score_centering_2026,bai2026rsc,han2026baselines,liu2026driftdistance} subtracts $\mu_q$ from $G(y)$ before multiplying by $A(y)$.
A full-vocabulary surrogate with detached coefficients is
\begin{equation}
\label{eq:sc_loss}
 \ell_{\mathrm{SC}}(y)=-\sg[A(y)]\left(\sg[w(y)]\log p(y)
 -\sum_v\sg[q(v)w(v)]\log p(v)\right).
\end{equation}
Writing $\Delta$ for the direction in Eq.~\eqref{eq:local_update}, its centered counterpart satisfies
\begin{align}
 \Delta_{\mathrm{SC}}&=\E_q[A(G-\mu_q)]=\E_q[(A-\bar A)G]=\Delta-\bar A\mu_q, \label{eq:drift}\\
 \bar A&=\alpha\KL(q\parallel p)-\KL(q\parallel t). \label{eq:mean_advantage}
\end{align}
The second line follows by averaging $A=\alpha\log(q/p)-\log(q/t)$.
A constant shift of $A$ cancels in Eq.~\eqref{eq:drift}.
For positive weights, the proof of Proposition~\ref{prop:sc_opd} applies with $A-\bar A$ in Eq.~\eqref{eq:logit_coordinate}, since a nonconstant advantage takes values on both sides of its mean under full support.
If any weight is zero, the centered direction vanishes precisely when $A=\bar A$ on all positive-weight tokens.
Per-sample normalization also matters. With $\psi$ from Appendix~\ref{app:per_token}, subtracting a constant $a$ shifts the centered direction by $-a\operatorname{Cov}_q(\psi,G)$.

Exact importance sampling gives $\mu_q=\E_p[g]=0$.
For a cap of $2$, use $\delta$ and $D$ from Appendix~\ref{sec:theory_is} and switch to logit coordinates, so $g(v)=e_v-p$.
Then $\mu_q=Dp-\delta$ and the full correction obeys
\begin{equation}
\label{eq:sc_chain}
 \|\Delta_{\mathrm{SC}}-\Delta\|_1=|\bar A|\,\|Dp-\delta\|_1
 \le 2|\bar A|D\le4|\bar A|\KL(q\parallel p).
\end{equation}
For $p\ne q$ and $\alpha>0$, the mean advantage is positive if $t=q$ and negative if $\KL(q\parallel t)>\alpha\KL(q\parallel p)$.

\subsection{An end token favored by the sampler}
Let $E$ denote an end-of-sequence token and suppose the student has reduced its probability below the teacher's.
If most draws from $q$ still end in $E$, subtracting the mean advantage can remove much of the signal to raise its logit.

\begin{lemma}[Recovery of an end-token logit]
\label{lem:eos_recovery}
At a fixed prefix use the trainer advantage $A=\log(t/p)$ and $m(v)=\min(p(v),2q(v))$.
Let $u_E$ and $c_E$ be the expected updates to logit $E$ without and with full-vocabulary centering.
Under the support assumptions of Proposition~\ref{prop:sc_opd}, if $p(E)\le2q(E)$, then
\begin{align}
 c_E &= u_E-p(E)D\bar A
      = p(E)\sum_v\bigl(m(v)+Dq(v)\bigr)\bigl(A(E)-A(v)\bigr), \label{eq:eos_pair}\\
 |c_E| &\le 3p(E)(1-q(E))\max_v|A(E)-A(v)|. \label{eq:eos_bound}
\end{align}
For fixed $p,t$ with $p(E)<t(E)$, as $q(E)\to1$, $c_E\to0$ and $u_E\to p(E)(1-p(E))A(E)>0$.
\end{lemma}

\begin{proof}
Since $m(E)=p(E)$, Eq.~\eqref{eq:logit_coordinate} gives $u_E=p(E)(A(E)-\sum_v m(v)A(v))$ and $\mu_q(E)=p(E)D$.
Equation~\eqref{eq:drift} gives the first equality in Eq.~\eqref{eq:eos_pair}. The second follows from $\sum_v(m(v)+Dq(v))=1$.
The $E$ summand vanishes, and $m(v)+Dq(v)\le3q(v)$ gives Eq.~\eqref{eq:eos_bound}.
For $v\ne E$, $m(v)\to0$ as $q(E)\to1$, giving the limit of $u_E$.
\end{proof}

\paragraph{A selective intervention.}
If we omit only the centering term on draws of $E$, the resulting logit direction $b_E$ satisfies
\begin{equation}
\label{eq:eos_mask}
 b_E-u_E=-p(E)D\bigl(\bar A-q(E)A(E)\bigr)=-p(E)D\sum_{v\ne E}q(v)A(v).
\end{equation}
Hence $b_E-u_E\to0$ in the same limit. Independent random exclusion with probability $\gamma$ leaves a fraction $1-\gamma$ of the expected correction.
At finite probabilities, a negative $\bar A$ and positive $D$ instead give $c_E>u_E$ under the lemma's assumptions.

\subsection{Approximating the correction with the recorded head}
\label{app:topk_tail}
\label{app:sc_analysis}

The centered runs record the sampler's top $K=128$ tokens $H$ and approximate the remaining probabilities on $T=\mathcal V\setminus H$ by a multiple of $p$~\citep{score_centering_2026}.
For $p_T=p(T)$, $q_T=q(T)$ and a floor $\epsilon>0$, let $\rho=\max(q_T,\epsilon)/\max(p_T,\epsilon)$. TIS with cap $2$ uses $m=\min(p,2q)$ and $\lambda=\min(1,2\rho)$. Unit weights use $m=q$ and $\lambda=\rho$.
Since $\E_p[g]=0$, we can write the tail contribution as $-\lambda\sum_{v\in H}p(v)g(v)$, giving
\begin{equation}
\label{eq:app_mu_hat}
 \widehat\mu_q=\sum_{v\in H}\bigl(m(v)-\lambda p(v)\bigr)g(v).
\end{equation}
We detach these coefficients. With a fixed head and no gating, subtracting $a$ from $A$ changes the expected direction by $-a(\mu_q-\widehat\mu_q)$.
For TIS with cap $2$, a nonempty tail and inactive floors, the logit error is bounded by $4q_T\|q(\cdot\mid T)-p(\cdot\mid T)\|_1$.
Indeed, $m(v)$ is $2$-Lipschitz in $q(v)$ for fixed $p(v)$, and $\|e_v-p\|_1\le2$.

For TIS with cap $2$ and $E\in H$ satisfying the lemma, $\widehat\mu_q(E)=p(E)\widehat D$, where $\widehat D=\sum_{v\in H}\delta(v)+(1-\lambda)p_T$.
The differences from $u_E$ in Eqs.~\eqref{eq:eos_pair} and~\eqref{eq:eos_mask} use $\widehat D$ in place of $D$.
In the pairwise sum in Eq.~\eqref{eq:eos_pair}, replacing $D$ by $\widehat D$ also requires adding $p(E)(D-\widehat D)A(E)$ because $\sum_v(m(v)+\widehat Dq(v))=1-D+\widehat D$.
For normalized probabilities, $\lambda p_T=\min(p_T,2\max(q_T,\epsilon))\ge\sum_{v\in T}m(v)$.
Consequently $0\le D-\widehat D\le\lambda p_T$ and the floor can leave a residual as $q(E)\to1$.
These formulas use the same $q$ for the draw and the recorded head.

\end{document}